\pdfoutput=1
\documentclass[10pt,twocolumn,letterpaper]{article}

\usepackage[pagenumbers]{cvpr}

\usepackage[T1]{fontenc}
\usepackage{cuted}
\usepackage{currfile}
\usepackage{caption}
\usepackage{graphicx}
\usepackage{amsmath,amssymb,amsfonts}
\usepackage{booktabs}
\usepackage{multirow}
\usepackage{xspace}
\usepackage{xcolor}
\usepackage{colortbl}
\usepackage{bm}
\usepackage{placeins}

\newcommand{\method}{ZIPP\xspace}
\newcommand{\papertitle}{ZIPP: Fast and Pixel-Precise Refinement of 3D Reconstructions}
\newcommand{\papertitleplain}{ZIPP: Fast and Pixel-Precise Refinement of 3D Reconstructions}
\AtBeginDocument{\hypersetup{pdftitle={\papertitleplain}}}

\usepackage{tikz}
\usetikzlibrary{positioning,arrows.meta,fit,calc,backgrounds,decorations.pathreplacing,shapes.geometric}
\definecolor{bpOurs}{HTML}{C2410C}
\definecolor{bpPrior}{HTML}{8C8C8C}
\definecolor{bpNote}{HTML}{5F6470}

\newcommand{\uq}{\mathbf{u}_i}
\newcommand{\upr}{\mathbf{u}_{ij}}
\newcommand{\ume}{\hat{\mathbf{u}}_{ij}}
\newcommand{\utr}{\mathbf{u}^\star_{ij}}

\definecolor{rankA}{HTML}{F6BDB6}
\definecolor{rankB}{HTML}{FCE1C4}
\definecolor{rankC}{HTML}{FDF4C8}
\newcolumntype{C}{>{\columncolor{white}[\tabcolsep][0pt]}c}
\newcolumntype{Q}{>{\columncolor{white}[\tabcolsep][0pt]}r}
\newcommand{\fst}[1]{\cellcolor{rankA}#1}
\newcommand{\snd}[1]{\cellcolor{rankB}#1}
\newcommand{\trd}[1]{\cellcolor{rankC}#1}

\makeatletter
\@ifpackageloaded{lineno}{%
  \ifdefined\IfFormatAtLeastTF
    \IfFormatAtLeastTF{2025-06-01}{%
      \RemoveFromHook{build/column/before}[lineno]%
      \AddToHook{build/column/after}{%
        \setbox\@outputbox\vbox{%
          \boxmaxdepth\@maxdepth
          \protected@write\@auxout{}{\string\def\string\@LN@column{\if@firstcolumn1\else2\fi}}%
          \box\@outputbox}}%
    }{}%
  \fi
}{}
\makeatother

\usepackage{microtype}
\usepackage{array}
\DeclareMathSizes{7.2}{7.2}{6.5}{5.5}

\definecolor{cvprblue}{rgb}{0.21,0.49,0.74}
\usepackage[pagebackref,breaklinks,colorlinks,allcolors=cvprblue]{hyperref}
\AtEndPreamble{\crefname{appendix}{Appendix}{Appendices}\Crefname{appendix}{Appendix}{Appendices}}

\title{\papertitle}

\author{Tianhan Xu$^{1}$ \qquad Tatsuya Harada$^{1,2}$\\
$^{1}$The University of Tokyo \qquad $^{2}$RIKEN\\[2pt]
\href{https://xth430.github.io/zipp/}{\textcolor[HTML]{C2410C}{\texttt{https://xth430.github.io/zipp/}}}}

\begin{document}
\maketitle
\newcommand{\teaserTFF}{66}\newcommand{\teaserTPP}{12.9}
\newcommand{\teaserMedFF}{1.68}\newcommand{\teaserMedPP}{0.42}
\definecolor{tInk}{HTML}{1F1F1F}\definecolor{tGrid}{HTML}{EAEAEA}\definecolor{tTag}{HTML}{A3A3A3}
\definecolor{tCbTop}{rgb}{0.9644,0.8438,0.2734}
\begin{strip}
\centering
\raisebox{0pt}[\dimexpr\height-12pt\relax]{%
\begin{tikzpicture}[x=1in, y=1in, every node/.style={inner sep=0pt, outer sep=0pt}]
\useasboundingbox (0,0) rectangle (6.8750,2.7098);
\node[anchor=south west] at (0,0) {\includegraphics[width=5.1252in,height=2.7098in]{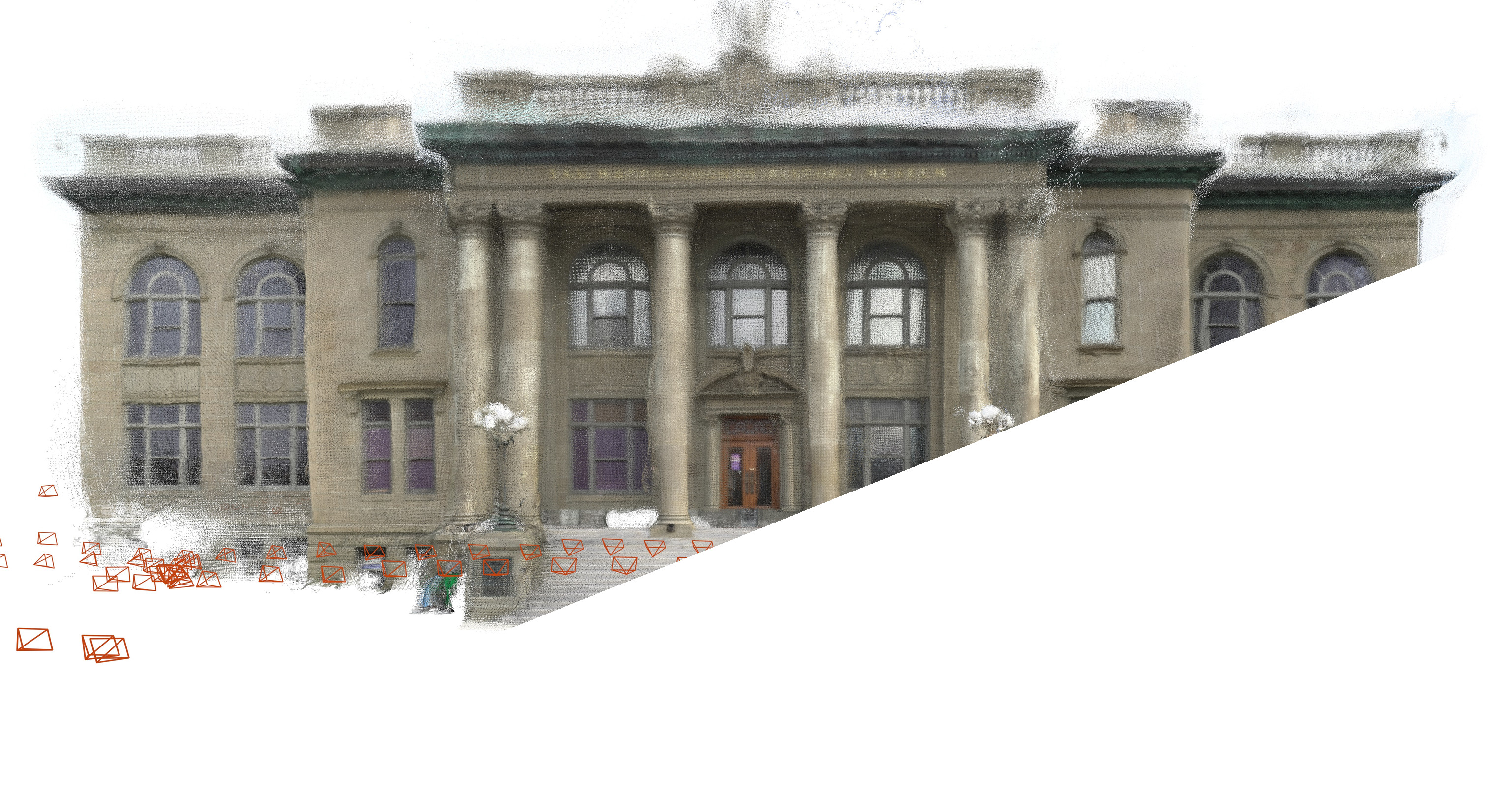}};
\begin{scope}
  \clip (0.1370,0.0000) -- (5.1252,1.9953) -- (5.1252,0.0000) -- cycle;
  \node[anchor=south west] at (0,0) {\includegraphics[width=5.1252in,height=2.7098in]{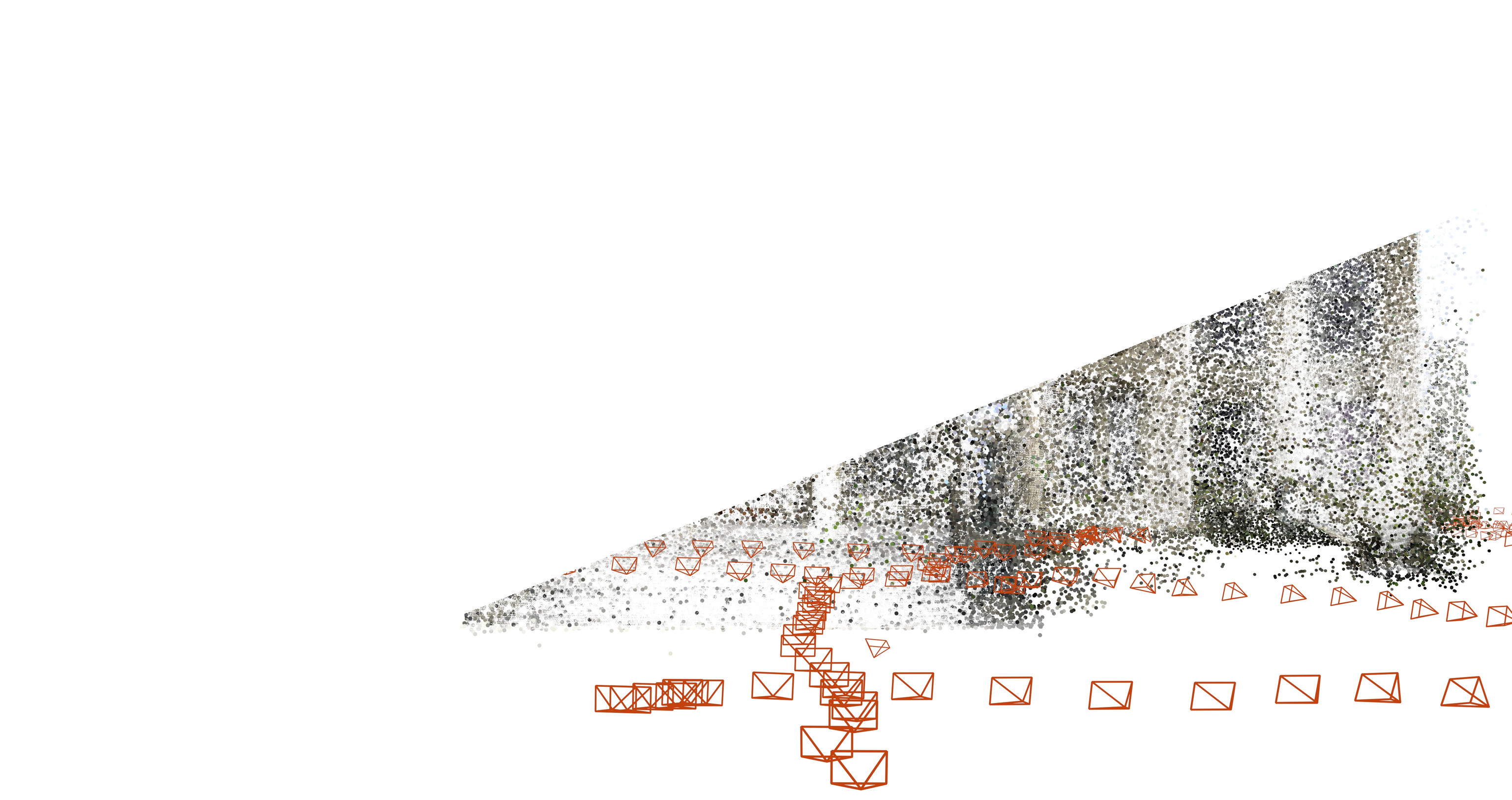}};
\end{scope}
\fill[white] (0,0.775) rectangle (0.032,0.915);
\node[anchor=base west, font=\fontsize{7.5}{9}\selectfont\bfseries, text=tInk] at (0.0615,0.2503) {(a)};
\node[anchor=base west, font=\fontsize{8}{9.6}\selectfont\bfseries, text=tInk] at (0.2300,0.2503) {1{,}106 unposed, uncalibrated images};
\node[anchor=base west, font=\fontsize{7}{8.4}\selectfont] at (0.2300,0.0909) {\textcolor{tInk}{\mbox{VGGT-$\Omega$} \teaserTFF\,s}\quad\textcolor{bpOurs}{\bfseries + \method{} \teaserTPP\,s}};
\node[anchor=base east, font=\fontsize{7.5}{9}\selectfont\bfseries, text=tInk] at (5.2902,2.6198) {(b)};
\node[anchor=base, font=\fontsize{7}{8.4}\selectfont, text=tInk] at (5.7002,2.6198) {VGGT-$\Omega$};
\node[anchor=base, font=\fontsize{7}{8.4}\selectfont, text=bpOurs] at (6.4851,2.6198) {+ \method};
\node[anchor=south west] at (5.3252,1.8399) {\includegraphics[width=0.7499in,height=0.7499in]{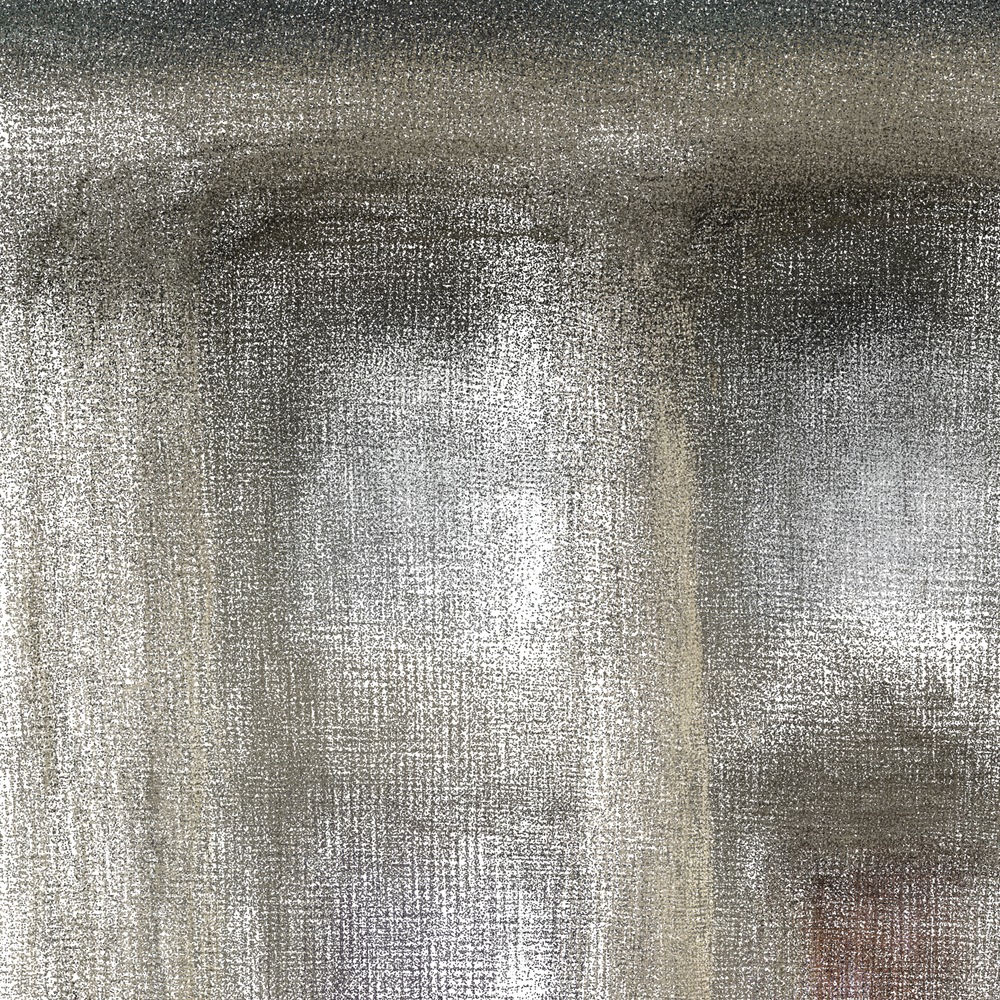}};
\draw[tInk, line width=0.5pt] (5.3252,1.8399) rectangle +(0.7499,0.7499);
\node[anchor=south west] at (6.1101,1.8399) {\includegraphics[width=0.7499in,height=0.7499in]{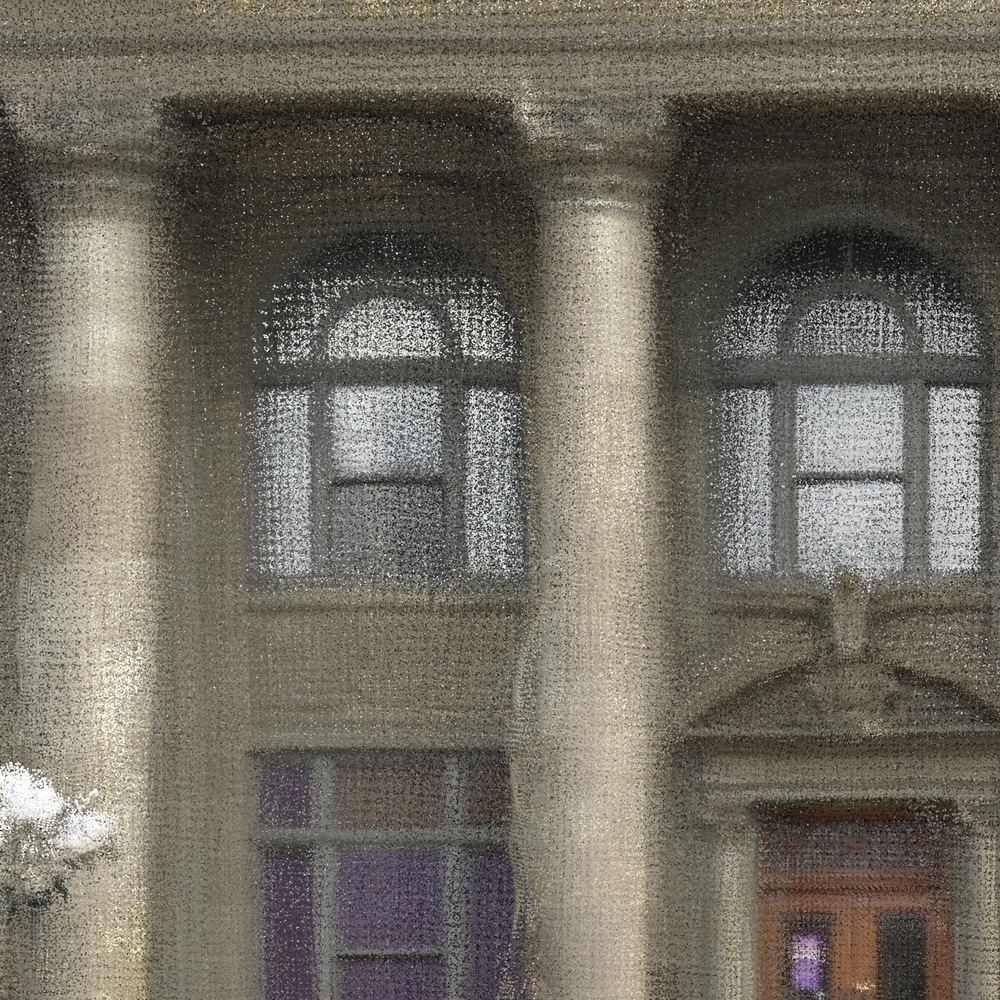}};
\draw[tInk, line width=0.5pt] (6.1101,1.8399) rectangle +(0.7499,0.7499);
\node[anchor=west, font=\fontsize{7}{8.4}\selectfont, text=bpNote] (cbl) at (5.3252,0.9550) {camera rotation error};
\coordinate (cb0) at ($(cbl.east)+(0.05,-0.016)$);
\coordinate (cbR) at (6.8600,0.9710);
\coordinate (cb1) at ($(cb0)!{1/1.07}!(cbR)$);
\path let \p1=(cb0), \p2=(cb1) in node[anchor=south west] at (cb0) {\includegraphics[width=\dimexpr\x2-\x1\relax,height=\dimexpr\y2-\y1\relax]{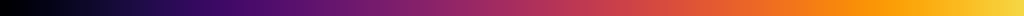}};
\fill[tCbTop] (cb1 |- cb0) -- (cbR |- 0,0.9550) -- (cb1) -- cycle;
\draw[black, line width=0.3pt] (cb0) rectangle (cb1);
\draw[black, line width=0.3pt] (cb1 |- cb0) -- (cbR |- 0,0.9550) -- (cb1);
\path ($(cb0)!0.0000!(cb1 |- cb0)$) coordinate (t);
\draw[black, line width=0.4pt] (t) -- +(0,-0.021);
\node[anchor=north west, font=\fontsize{7}{8.4}\selectfont] at ($(t)+(0,-0.028)$) {0.3\textdegree{}};
\path ($(cb0)!0.5229!(cb1 |- cb0)$) coordinate (t);
\draw[black, line width=0.4pt] (t) -- +(0,-0.021);
\node[anchor=north, font=\fontsize{7}{8.4}\selectfont] at ($(t)+(0,-0.028)$) {1\textdegree{}};
\path ($(cb0)!1.0000!(cb1 |- cb0)$) coordinate (t);
\draw[black, line width=0.4pt] (t) -- +(0,-0.021);
\node[anchor=north east, font=\fontsize{7}{8.4}\selectfont] at ($(t)+(0,-0.028)$) {$\geq$3\textdegree{}};
\node[anchor=south west] at (5.3252,1.0500) {\includegraphics[width=0.7499in,height=0.7499in]{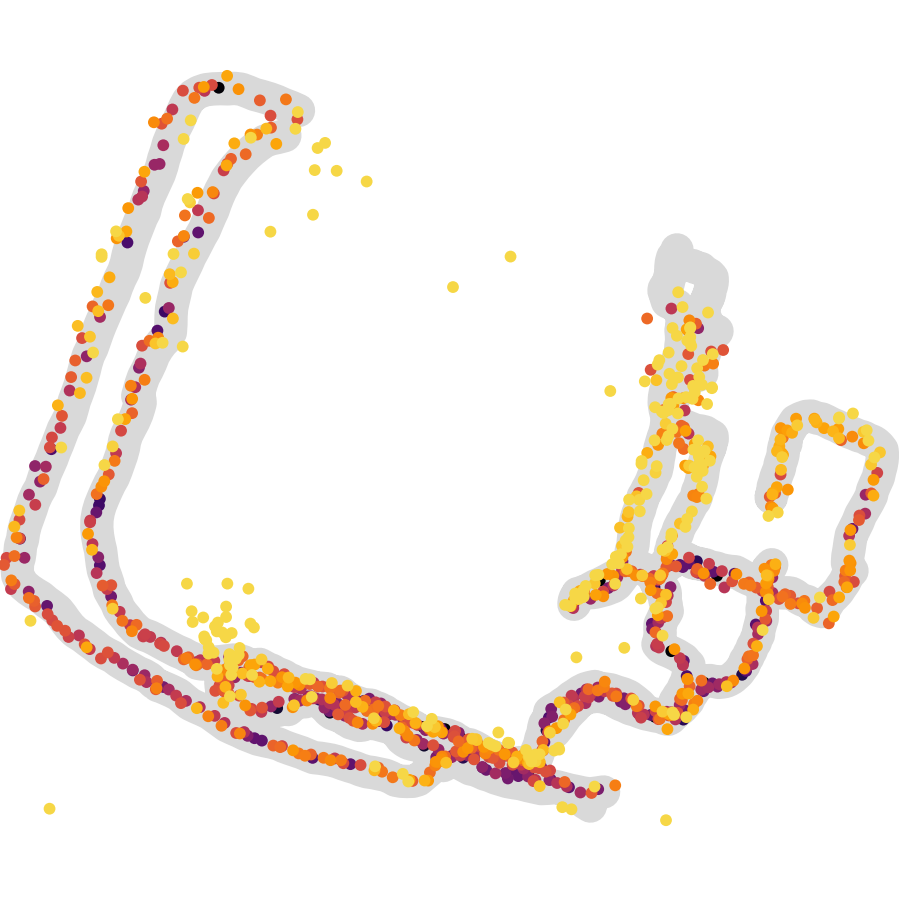}};
\node[anchor=north east, align=right, font=\fontsize{7}{7.8}\selectfont, text=tInk] at (6.0751,1.7999) {median\\\teaserMedFF\textdegree{}};
\node[anchor=south west] at (6.1101,1.0500) {\includegraphics[width=0.7499in,height=0.7499in]{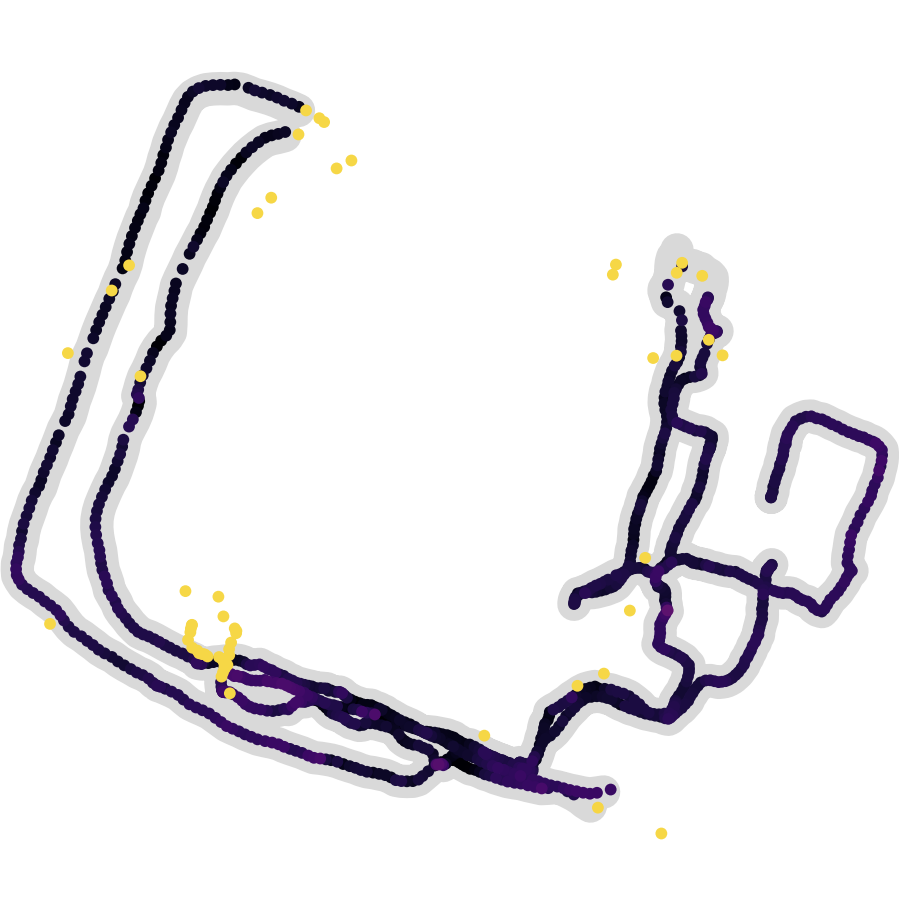}};
\node[anchor=north east, align=right, font=\fontsize{7}{7.8}\selectfont, text=tInk] at (6.8600,1.7999) {median\\\teaserMedPP\textdegree{}};
\node[anchor=base east, font=\fontsize{7.5}{9}\selectfont\bfseries, text=tInk] at (5.2902,0.6700) {(c)};
\node[anchor=base west, font=\fontsize{7}{8.4}\selectfont, text=tInk] at (5.3252,0.6700) {ETH3D AUC@1};
\node[anchor=base east, font=\fontsize{7}{8.4}\selectfont] (lg2) at (6.8600,0.5750) {\textcolor{bpOurs}{+ \method}};
\fill[bpOurs] ($(lg2.base west)+(-0.03,0.0)$) rectangle +(-0.05,0.05);
\node[anchor=base east, font=\fontsize{7}{8.4}\selectfont] (lg1) at ($(lg2.base west)+(-0.12,0)$) {initial};
\fill[bpPrior] ($(lg1.base west)+(-0.03,0.0)$) rectangle +(-0.05,0.05);
\draw[tGrid, line width=0.4pt] (5.3252,0.3950) -- (6.8600,0.3950);
\draw[tGrid, line width=0.4pt] (5.3252,0.5500) -- (6.8600,0.5500);
\fill[bpPrior] (5.3866,0.2400) rectangle (5.5033,0.3122);
\node[anchor=south, inner sep=0.6pt, fill=white, font=\fontsize{7}{8.4}\selectfont, text=tInk] at (5.4450,0.3157) {23};
\fill[bpOurs] (5.5155,0.2400) rectangle (5.6322,0.5100);
\node[anchor=north, inner sep=0.6pt, font=\fontsize{7}{8.4}\selectfont, text=white] at (5.5739,0.5060) {87};
\node[anchor=north east, rotate=25, inner sep=0.5pt, font=\fontsize{7}{8.4}\selectfont] at (5.5794,0.2250) {\mbox{VGGT-$\Omega$}};
\fill[bpPrior] (5.6936,0.2400) rectangle (5.8102,0.2578);
\node[anchor=south, inner sep=0.6pt, fill=white, font=\fontsize{7}{8.4}\selectfont, text=tInk] at (5.7519,0.2618) {6};
\fill[bpOurs] (5.8225,0.2400) rectangle (5.9391,0.4778);
\node[anchor=north, inner sep=0.6pt, font=\fontsize{7}{8.4}\selectfont, text=white] at (5.8808,0.4738) {77};
\node[anchor=north east, rotate=25, inner sep=0.5pt, font=\fontsize{7}{8.4}\selectfont] at (5.8864,0.2250) {VGGT};
\fill[bpPrior] (6.0005,0.2400) rectangle (6.1172,0.2663);
\node[anchor=south, inner sep=0.6pt, fill=white, font=\fontsize{7}{8.4}\selectfont, text=tInk] at (6.0588,0.2703) {8};
\fill[bpOurs] (6.1294,0.2400) rectangle (6.2461,0.5027);
\node[anchor=north, inner sep=0.6pt, font=\fontsize{7}{8.4}\selectfont, text=white] at (6.1878,0.4987) {85};
\node[anchor=north east, rotate=25, inner sep=0.5pt, font=\fontsize{7}{8.4}\selectfont] at (6.1933,0.2250) {$\pi$\textsuperscript{3}};
\fill[bpPrior] (6.3075,0.2400) rectangle (6.4241,0.2869);
\node[anchor=south, inner sep=0.6pt, fill=white, font=\fontsize{7}{8.4}\selectfont, text=tInk] at (6.3658,0.2909) {15};
\fill[bpOurs] (6.4364,0.2400) rectangle (6.5530,0.4920);
\node[anchor=north, inner sep=0.6pt, font=\fontsize{7}{8.4}\selectfont, text=white] at (6.4947,0.4880) {81};
\node[anchor=north east, rotate=25, inner sep=0.5pt, font=\fontsize{7}{8.4}\selectfont] at (6.5003,0.2250) {DA3-G};
\fill[bpPrior] (6.6144,0.2400) rectangle (6.7311,0.2500);
\node[anchor=south, inner sep=0.6pt, fill=white, font=\fontsize{7}{8.4}\selectfont, text=tInk] at (6.6727,0.2540) {3};
\fill[bpOurs] (6.7434,0.2400) rectangle (6.8600,0.4741);
\node[anchor=north, inner sep=0.6pt, font=\fontsize{7}{8.4}\selectfont, text=white] at (6.8017,0.4701) {76};
\node[anchor=north east, rotate=25, inner sep=0.5pt, font=\fontsize{7}{8.4}\selectfont] at (6.8222,0.2250) {MapAny.};
\node[anchor=east, inner sep=0.4pt, font=\fontsize{7}{8.4}\selectfont, text=tTag] at (5.3200,0.3950) {50};
\node[anchor=east, inner sep=0.4pt, font=\fontsize{7}{8.4}\selectfont, text=tTag] at (5.3200,0.5500) {100};
\draw[black, line width=0.5pt] (5.3252,0.2400) -- (6.8600,0.2400);
\end{tikzpicture}}
\captionsetup{hypcap=false}

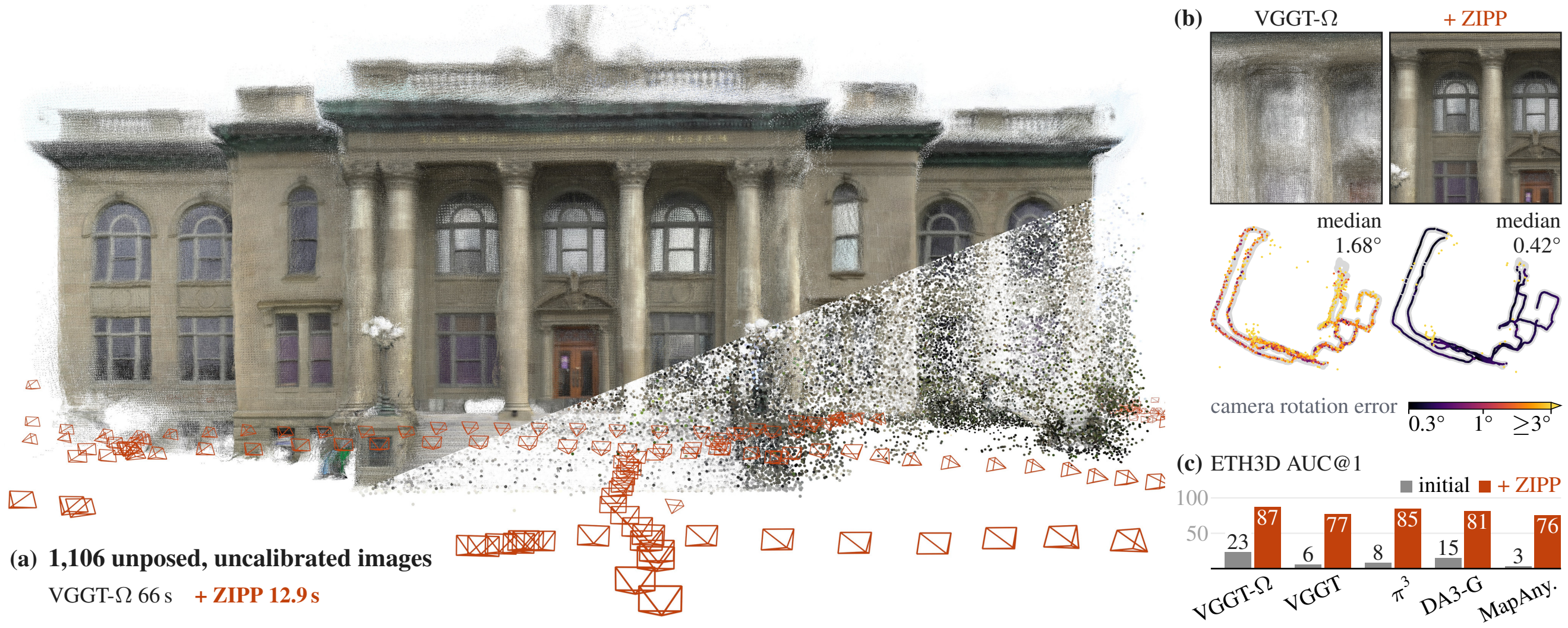
\captionof{figure}{\textbf{\method refines a 1{,}106-view reconstruction in 12.9 seconds.} (a)~Courthouse~\cite{knapitsch2017tanks} reconstructed from unposed, uncalibrated images, with the dense fusion above and the refined sparse points and cameras below. (b)~Refinement reveals finer architectural details and reduces median camera rotation error from $1.68^\circ$ to $0.42^\circ$. (c)~Without retraining, \method consistently improves camera accuracy across diverse feed-forward models on ETH3D.}
\captionsetup{hypcap=true}
\label{fig:teaser}
\end{strip}

\begin{abstract}
Feed-forward models reconstruct 3D scenes from hundreds of images in a single pass, but the resulting geometry often lacks precision.
To improve reconstruction accuracy, recent methods adopt bundle adjustment from classical structure from motion, jointly refining camera parameters and 3D points.
However, establishing the required correspondences typically involves searching over large image regions or performing expensive multi-view reasoning.
This step alone can take longer than the initial reconstruction.
Our key observation is that the initial reconstruction, while imperfect, already tells us where to look for correspondences.
When projected into other views, the predicted 3D points often fall within a few pixels of their true correspondences.
Building on this observation, we introduce \method, which refines 3D reconstructions by reducing correspondence estimation to local alignment.
We show that a small CNN applied independently to each image suffices for accurate alignment.
\method reuses each image's feature pyramid across all overlapping image pairs to progressively refine the projected locations of sampled points from coarse to fine, yielding precise correspondences for self-calibrating bundle adjustment.
On ETH3D, \method raises pose AUC at $1^\circ$ from 23.3 to 87.1, achieving nearly identical accuracy to dense two-view matching while estimating correspondences over $300\times$ faster at comparable resolutions.
The gains span a wide range of scenes and scales, from individual objects captured in a handful of images to large indoor and outdoor environments reconstructed from thousands of views, and refinement consistently takes less time than the initial reconstruction.
Trained in just 74 minutes on a single GPU, the same network improves camera accuracy across all eight feed-forward models we evaluate.
Without retraining, \method also improves classical COLMAP reconstructions, even for cameras with a $195^\circ$ fisheye field of view.
\end{abstract}

\section{Introduction}
\label{sec:intro}
Recent advances in feed-forward 3D reconstruction~\cite{wang2025vggt,wang2026pi3,wang2026vggtomega} have made it possible to recover camera parameters and dense scene geometry from hundreds of unordered images in a single forward pass.
While these models produce compelling reconstructions with remarkable efficiency, their geometric accuracy remains a challenge.
Even small errors in camera parameters can lead to misaligned surfaces and obscure fine geometric details (\cref{fig:teaser}(b)).

A natural way to improve these predictions is to revisit bundle adjustment (BA)~\cite{triggs2000ba}, a cornerstone of classical structure from motion (SfM)~\cite{schoenberger2016colmap,pan2024glomap}.
By jointly optimizing camera parameters and 3D points against observations across multiple views, BA can substantially improve reconstruction accuracy.
Its effectiveness, however, depends on the availability of precise image correspondences.
Recent approaches obtain these correspondences through feature matching~\cite{duisterhof2025mast3rsfm}, point tracking~\cite{wang2025vggt}, or dense correspondence estimation~\cite{dmap2026}.
Establishing them can take longer than the initial reconstruction itself, eroding much of the computational advantage of feed-forward models.

The role of image matching changes fundamentally when we refine a feed-forward reconstruction.
In classical SfM, correspondences are established to recover the geometry of a scene.
In feed-forward reconstruction, we already have an estimate of that geometry.
Both the cameras and the 3D structure are available before any matching begins.
How much of the original matching problem remains?
We find that even an imperfect reconstruction can provide a remarkably good estimate of where corresponding points lie.
For example, when projecting the 3D points predicted by \mbox{VGGT-$\Omega$}~\cite{wang2026vggtomega} into other views on ETH3D~\cite{schops2017eth3d}, we observe a median projection error of just 1.9 input pixels, with 90\% of the projections falling within 5.9 pixels of their true correspondences.
These statistics, computed over 1.3 million projections across all 13 scenes with publicly available ground-truth depth (\cref{supp:errstruct}), suggest that much of the correspondence search has already been resolved by the initial reconstruction.

What remains is to determine precisely where each projected point should lie in the target image.
We introduce \method (Zoom-In Pixel-Precise alignment), which progressively zooms in on each correspondence through a pyramid of image features (\cref{fig:overview}).
Starting from the locations predicted by the initial geometry, \method performs local alignment from coarse to fine, yielding precise correspondences for self-calibrating bundle adjustment.
Restricting the search to a small region around each projection also simplifies the learning problem.
We find that a small CNN applied independently to each image suffices for accurate alignment, without any learned interaction across views.
The resulting features can be reused across all overlapping views and throughout refinement.

On ETH3D, \method reduces the median projection error of \mbox{VGGT-$\Omega$} from 1.9 to 0.14 pixels and improves its pose AUC at $1^\circ$ from 23.3 to 87.1.
\method achieves nearly identical accuracy to a dense two-view matcher at comparable resolutions while establishing correspondences in just 11.3\,ms per image rather than 3.46\,s, a $306\times$ speedup (\cref{tab:measswap}).

The gains span a wide range of scenes and scales, from weakly textured objects captured in a handful of images to indoor and outdoor environments reconstructed from thousands of views (\cref{tab:main,tab:eyeful,sec:exp:main}).
On the 6{,}042 images of the Eyeful Tower kitchen scene, \method completes refinement in just 156 seconds, about a third of the time required for the initial feed-forward reconstruction (\cref{tab:supp:time}).
The same feature network generalizes across reconstruction models and camera types.
Trained in just 74 minutes on a single GPU, it improves all eight feed-forward models we evaluate, raising pose AUC at $1^\circ$ by 64 to 76 points on ETH3D (\cref{tab:plugin}).
Without retraining, \method also improves reconstructions initialized by COLMAP~\cite{schoenberger2016colmap}, even for cameras with a $195^\circ$ fisheye field of view (\cref{tab:supp:fisheye}).

Fast and accurate reconstruction also benefits downstream applications that rely on precise 3D geometry. For example, when paired with a recent high-speed 3D Gaussian splatting framework~\cite{scolari2026perfgs}, \method enables reconstruction from 185 uncalibrated images in just 37.7 seconds of computation, achieving a $16\times$ speedup over COLMAP initialization at comparable rendering quality (\cref{fig:nvs}).
\IfFileExists{fig/overview_float.tex}{\begin{figure*}[t]
\centering
\includegraphics[width=\linewidth]{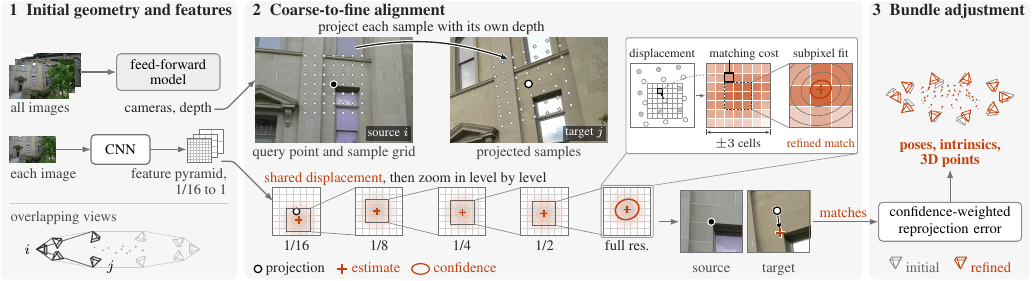}%
\caption{\textbf{Overview of \method.}
(1)~A small CNN extracts a feature pyramid independently from each image, while the initial reconstruction predicts where each query pixel appears in overlapping views.
(2)~From these projections, \method first estimates a single displacement per image pair and then zooms in on each correspondence level by level.
(3)~Bundle adjustment uses the refined correspondences and their confidence estimates to jointly update camera parameters and 3D points.}
\label{fig:overview}
\end{figure*}
}{}

\section{Related Work}
\label{sec:related}

\paragraph{Feed-forward 3D reconstruction and refinement.}
Classical structure from motion (SfM) recovers camera parameters and 3D structure from image correspondences~\cite{schoenberger2016colmap,pan2024glomap}.
Dense point map regression~\cite{wang2024dust3r,leroy2024mast3r} introduced an alternative approach in which geometry is predicted directly from images.
Recent models such as VGGT~\cite{wang2025vggt} extend this capability to hundreds of views, jointly estimating camera parameters and dense scene geometry~\cite{wang2026pi3,dvlt2026,lin2025da3,keetha2026mapanything,zipmap2026,wang2026vggtomega}.
These predictions provide a natural initialization for geometric optimization, and several approaches further improve reconstruction accuracy through global alignment~\cite{liu2025vggtx} or bundle adjustment using point tracks and feature matches~\cite{wang2024vggsfm,duisterhof2025mast3rsfm,meza2026benchmark}.

\paragraph{Correspondence estimation for 3D reconstruction.}
Establishing accurate correspondences across images has long been a central problem in 3D reconstruction.
Sparse methods detect distinctive keypoints and match their local descriptors~\cite{lowe2004sift,detone2018superpoint}, while learned matchers can use context from both images to resolve ambiguous matches~\cite{sarlin2020superglue,lindenberger2023lightglue,nordstrom2026loma}.
Detector-free~\cite{sun2021loftr,wang2024eloftr,he2024dfsfm} and dense matching methods~\cite{edstedt2023dkm,edstedt2024roma,edstedt2025romav2} extend correspondence estimation to regular image grids.
Many of these methods first identify corresponding regions through global matching and then refine the match locations with a learned network applied separately to each image pair.

Closest to our work, DMap~\cite{dmap2026} uses learned correspondences to refine feed-forward reconstructions through bundle adjustment.
It adapts the features of the feed-forward model with a multi-view transformer, finds initial correspondences through global nearest-neighbor search, and refines them with a pairwise convolutional network.
\method projects 3D points directly into the target image and refines their locations by locally comparing independently extracted features, without any learned interaction across views.

\paragraph{Geometry-guided local alignment.}
In visual odometry and SLAM, estimates of camera motion and scene structure guide the search for corresponding points across frames~\cite{davison2005activesearch,klein2007ptam,murai2025mast3rslam}.
Following RAFT~\cite{teed2020raft}, DROID-SLAM~\cite{teed2021droid} and DPVO~\cite{teed2022dpvo} compute feature correlations around reprojected locations and use learned updates to refine correspondences before bundle adjustment.
Feed-forward reconstruction makes similar geometric priors available for unordered image collections without requiring temporal continuity or a previously constructed map.

Local alignment has also been studied extensively in image registration~\cite{lucas1981lk,baker2004lk}, direct visual odometry~\cite{engel2018dso}, keypoint refinement~\cite{dusmanu2020multiview}, and featuremetric optimization~\cite{tang2019banet,vonstumberg2020gnnet,sarlin2021pixloc}.
PixSfM~\cite{lindenberger2021pixsfm} uses features extracted independently from each image to refine tentative keypoint matches and subsequently optimize camera poses and 3D points.
While PixSfM refines existing correspondences, \method establishes them directly from an approximate 3D reconstruction by locally aligning projected points across views.

\section{Method}
\label{sec:method}

Given a set of images and an initial 3D reconstruction consisting of camera parameters and depth maps, \method jointly refines camera poses, intrinsics, and 3D points. As illustrated in \cref{fig:overview}, we first extract a feature pyramid independently from each image and select overlapping views based on the initial geometry. We then progressively refine the projected locations of sampled points through coarse-to-fine alignment, using the resulting correspondences to update the geometry through bundle adjustment.

\subsection{From Projections to Correspondences}
\label{sec:features}
For each source image $I_i$, we use the initial geometry to select up to 32 overlapping target images, following DMap~\cite{dmap2026}. We sample query pixels on a regular grid in $I_i$.

We back-project each query pixel $\uq$ to a 3D point $\mathbf X_i(\uq)$ using its predicted depth. For each selected target image $I_j$, we then obtain an initial estimate of the correspondence by projecting this point to $\upr=\pi_j(\mathbf X_i(\uq))$, where $\pi_j$ denotes the projection function of camera $j$. As discussed in \cref{sec:intro}, this projection often lies within a few pixels of the true correspondence. We therefore express the refined correspondence as
\begin{equation}
\ume =
\underbrace{\upr}_{\text{Geometric projection}}+
\underbrace{\boldsymbol\Delta_{ij}}_{\text{Image displacement}}.
\label{eq:projection}
\end{equation}
Since the initial geometry already provides $\upr$, establishing the correspondence reduces to estimating a small two-dimensional displacement $\boldsymbol\Delta_{ij}$ from image features.

\paragraph{Per-image features.}
With the search restricted to a small region around each projection, we find that a CNN with 10.9 million parameters suffices for accurate local alignment. We apply it independently to each image $I_i$ to extract a feature pyramid~\cite{lin2017fpn} $\{F_i^s\}$ at strides $s\in\{16,8,4,2,1\}$, with a 64-dimensional, L2-normalized descriptor at each spatial location. We compute this pyramid only once per image and reuse it across all image pairs involving $I_i$. When bundle adjustment updates the geometry, we can therefore re-align the projected points without running the CNN again.

\subsection{Coarse-to-Fine Local Alignment}
\label{sec:dm}
We estimate $\boldsymbol\Delta_{ij}$ by progressively aligning image features from coarse to fine while keeping the camera parameters and scene geometry fixed.

\paragraph{Coarse alignment.}
\label{sec:align}
Even a small error in the relative camera pose can displace many projected points in a similar direction. We observe that a single 2D translation per image pair can correct much of this initial misalignment, reducing the median projection error on ETH3D from 1.9 to 0.9 pixels (\cref{supp:shared}). We exploit this property by letting all query pixels vote for a shared displacement before refining their locations individually.

At the coarsest level ($s=16$), we compare the feature of each query pixel with candidate features around its projected location in the target image. Applying a softmax to the feature similarities yields a distribution $p_{ij,q}(\boldsymbol\delta)$ over candidate displacements, where $q$ indexes the query pixels. We aggregate these distributions across all query pixels to estimate the shared displacement,
\begin{equation}
\boldsymbol\Delta_{ij}^{\mathrm{shared}} =
\operatorname*{arg\,max}_{\boldsymbol\delta}
\sum_q p_{ij,q}(\boldsymbol\delta).
\label{eq:pairprior}
\end{equation}
Voting with the full distributions lets agreement across queries resolve ambiguous matches. We shift all projections by this displacement, then search a smaller window around each shifted location to refine each match individually.

\paragraph{Fine alignment.}
To localize each correspondence more precisely, we compare features at multiple locations around the query pixel. Since their relative positions can change with viewpoint, we use the initial geometry to predict where each of these locations projects in the target image.

At each finer level $s\in\{8,4,2,1\}$, we sample a regular $7\times7$ grid of pixels $\mathcal N^s$ around the query pixel $\uq$ in the source image. As with the query pixel, we use the predicted depth of each sampled pixel $\mathbf v_i\in\mathcal N^s$ to compute its projection $\mathbf v_{ij}=\pi_j(\mathbf X_i(\mathbf v_i))$ into the target image. We then translate the projected samples together to find the displacement that best aligns their features with those in the source image. Specifically, we define the matching cost of a displacement $\boldsymbol\Delta$ as one minus the average inner product between corresponding descriptors,
\begin{equation}
C_{ij}^s(\boldsymbol\Delta)=1-\frac{1}{|\mathcal N^s|}
\sum_{\mathbf v_i\in\mathcal N^s}
\langle F_i^s(\mathbf v_i),F_j^s(\mathbf v_{ij}+\boldsymbol\Delta)\rangle,
\label{eq:cost}
\end{equation}
where we obtain descriptors at continuous image coordinates by bilinear interpolation. Using a separate depth for each sampled pixel preserves the local 3D structure, while sharing a single displacement keeps the search two-dimensional.

At each level, we evaluate \cref{eq:cost} over a window of $\pm3$ feature cells around the current estimate and refine the minimum along each axis by fitting a parabola to it and its two neighbors. The refined displacement then becomes the center of the window at the next finer level, and its value at the finest level yields the refined correspondence $\ume$ in \cref{eq:projection}. Together, the four levels let us search up to 45 input pixels along each axis at the default resolution while ultimately localizing correspondences with subpixel precision.

\paragraph{Correspondence confidence.}
The shape of the matching cost around its minimum reveals how precisely a correspondence can be localized. A sharp minimum indicates that the match can be localized precisely, whereas an elongated or flat minimum suggests ambiguity along one or both image directions. The cost at the minimum, in turn, indicates how well the features agree at that location.

We therefore assign higher weights to correspondences with sharper minima and lower matching costs. Given the Hessian $\mathbf H_{ij}$ of the matching cost and its minimum sampled value $C_{ij}^{\min}$ at the finest level, we compute
\begin{equation}
w_{ij}=\frac{\sqrt{\det\mathbf H_{ij}}}{2\max(C_{ij}^{\min},\epsilon)}.
\label{eq:info}
\end{equation}
Here, $\epsilon$ is a small constant for numerical stability, and we discard correspondences whose Hessian is not positive definite. We further analyze and validate this weighting in \cref{supp:laplace}.

\subsection{Bundle Adjustment}
\label{sec:ba}
Local alignment yields a set of weighted correspondences $(\uq,\ume,w_{ij})$. Correspondences originating from the same query pixel across different target images naturally form a multi-view track. Following DMap~\cite{dmap2026}, we represent each track by a single 3D point that moves along the viewing ray of its query pixel.

Specifically, for each query pixel $q$ in image $I_i$, we scale its initial depth $Z_i(\mathbf u_{i,q})$ by a factor $e^{\eta_{i,q}}$ and back-project it at the resulting depth to obtain the 3D point $\mathbf X_{i,q}$. We then estimate the camera parameters $\mathcal C$, comprising poses and intrinsics, together with the log-depth corrections $\boldsymbol\eta$ by minimizing the weighted reprojection error over all correspondences,
\begin{equation}
\min_{\mathcal C,\boldsymbol\eta}
\sum_{i,j,q} w_{ij,q}\,\rho\big(\|\pi_j(\mathbf X_{i,q})-\hat{\mathbf u}_{ij,q}\|\big)
+\frac{\|\boldsymbol\eta\|^2}{\sigma_z^2},
\label{eq:ba}
\end{equation}
where $\rho$ is a Cauchy loss that reduces the influence of outliers and the last term is a weak prior with scale $\sigma_z$ that regularizes poorly constrained depths. We solve \cref{eq:ba} on the GPU using Levenberg--Marquardt, eliminating the depth variables independently through the Schur complement~\cite{triggs2000ba}.

\paragraph{Re-alignment with updated geometry.}
\label{sec:remeasure}
More accurate correspondences improve the reconstruction, which in turn provides better initial projections for local alignment. We therefore project all query pixels again with the updated cameras and depths and repeat fine alignment at the two finest levels ($s=2,1$), which suffice for the small errors that remain. Bundle adjustment with the new correspondences and weights then yields the final camera parameters and 3D points.

\subsection{Learning Features for Local Alignment}
\label{sec:train}
We initialize our feature pyramid network with an ImageNet-pretrained VGG19-BN encoder~\cite{deng2009imagenet,simonyan2015vgg} and train it on subsets of MegaDepth~\cite{li2018megadepth}, CO3D~\cite{reizenstein2021co3d}, and ScanNet++~\cite{yeshwanth2023scannetpp}. To simulate initial projection errors, we perturb ground-truth correspondences in the target image, varying the magnitude across pyramid levels, and train the network to recover the original locations through local alignment. To retain realistic local geometry, we project the sampled pixels around each query pixel with the geometry predicted by a frozen \mbox{VGGT-$\Omega$}~\cite{wang2026vggtomega}.

We supervise the distribution over candidate displacements within each search window with cross-entropy, the refined location with a distance penalty, and the confidence with a Gaussian negative log-likelihood of the ground-truth correspondence. Training requires neither a separate confidence head nor backpropagation through bundle adjustment and takes only 74 minutes on a single GPU. We provide further details on the training data and objective in \cref{supp:net}.

\section{Experiments}
\label{sec:exp}

\subsection{Experimental Setup}
\label{sec:exp:setup}

\paragraph{Datasets and metrics.}
We report relative pose AUC on 25 ETH3D~\cite{schops2017eth3d} scenes and 840 image sets from Texture-Poor SfM (TP)~\cite{he2024dfsfm}, and absolute trajectory error (ATE) on nine TUM RGB-D~\cite{sturm2012tum} and eight ETH3D-SLAM~\cite{schops2019badslam} sequences. We further evaluate large-scale reconstruction on the apartment and kitchen scenes of Eyeful Tower~\cite{eyeful2023}.

\paragraph{Implementation.}
Unless otherwise stated, we initialize \method with \mbox{VGGT-$\Omega$}~\cite{wang2026vggtomega} and use the same feature network and alignment parameters across all datasets. We jointly refine camera poses, intrinsics, and 3D points, keeping intrinsics fixed only when provided by the evaluation protocol. We follow DMap~\cite{dmap2026} in both input resolution and camera calibration settings. By default, a single forward pass at the input resolution of the feed-forward model produces the entire feature pyramid. In the high-resolution setting, we recompute only the two finest feature levels at twice this resolution. ETH3D results use the high-resolution setting except where marked as default.

\paragraph{Runtime.}
We measure runtime on a single NVIDIA RTX PRO 6000 and time all matchers in \cref{tab:measswap} on the same hardware. In \cref{tab:main,tab:eyeful}, we use the runtimes DMap~\cite{dmap2026} reports on an RTX 5090. Correspondence estimation includes feature extraction and local alignment across all selected image pairs. Refinement additionally includes bundle adjustment, and total computation time includes the initial feed-forward reconstruction. Reported runtimes exclude image decoding. \Cref{tab:supp:time} includes it.

\begin{table}[t]
\centering
\caption{\textbf{Accuracy and efficiency of correspondence estimation.} On ETH3D, competing matchers operate at resolutions comparable to \method{}'s high-resolution setting. Time includes feature extraction.}
\label{tab:measswap}
\scriptsize
\setlength{\tabcolsep}{3.4pt}
\begin{tabular*}{\linewidth}{@{\extracolsep{\fill}}lccC@{}}
\toprule
& \multicolumn{2}{c}{ETH3D} & Texture-Poor\\
\cmidrule(lr){2-3}\cmidrule(l){4-4}
Method & AUC@1$^\circ\uparrow$ & ms/image$\downarrow$ & AUC@3$^\circ\uparrow$\\
\midrule
\mbox{VGGT-$\Omega$}~\cite{wang2026vggtomega} & 23.28 & -- & 3.56\\
\midrule
SP+LG~\cite{detone2018superpoint,lindenberger2023lightglue} & 78.40 & \trd{215} & 30.44\\
SP+LG + K2S~\cite{kim2024keypt2subpx} & 79.41 & 301 & 31.01\\
LoMa-G~\cite{nordstrom2026loma} & \trd{85.55} & 539 & \trd{63.40}\\
RoMa~v2~\cite{edstedt2025romav2} & \snd{87.09} & 3{,}455 & \snd{65.91}\\
\midrule
\method (default) & 83.99 & \fst{4.9} & \fst{68.12}\\
\method (high res.) & \fst{87.10} & \snd{11.3} & --\\
\bottomrule
\end{tabular*}
\end{table}

\subsection{Accuracy and Efficiency of Local Alignment}
\label{sec:exp:measswap}

Given an initial reconstruction, local alignment suffices to achieve the pose accuracy of dense two-view matching (\cref{tab:measswap}). To isolate the effect of correspondence estimation, we keep the initial \mbox{VGGT-$\Omega$} reconstruction, overlapping image pairs, and bundle adjustment fixed, varying only the correspondences and their associated weights. For RoMa~v2, we sample its dense correspondence field at the same query pixels used by \method{} (\cref{supp:matchers}).

On ETH3D, \method achieves nearly identical pose accuracy to RoMa~v2 (87.10 vs. 87.09 AUC at 1$^\circ$) while estimating correspondences $306\times$ faster (11.3\,ms vs. 3.46\,s per image). \method also surpasses all evaluated sparse matchers in both accuracy and speed. At the default resolution, a single CNN forward pass per image suffices to achieve 83.99 AUC at 1$^\circ$, with correspondence estimation taking just 4.9\,ms per image. On Texture-Poor SfM, \method achieves the highest accuracy among all evaluated matchers, outperforming RoMa~v2 by 2.21 AUC points at 3$^\circ$.

\begin{table}[t]
\centering
\caption{\textbf{Reconstruction from unordered images.} We report pose AUC (\%) and computation time in seconds per scene or image set. We evaluate \mbox{VGGT-$\Omega$} ourselves and use other baseline results from DMap~\cite{dmap2026}.}
\label{tab:main}
\scriptsize
\setlength{\tabcolsep}{1.75pt}
\begin{tabular}{@{}lcccrcccQ@{}}
\toprule
 & \multicolumn{4}{c}{ETH3D} & \multicolumn{4}{c}{Texture-Poor} \\
\cmidrule(lr){2-5}\cmidrule(l){6-9}
Method & @1$\uparrow$ & @3$\uparrow$ & @5$\uparrow$ & sec$\downarrow$ & @3$\uparrow$ & @5$\uparrow$ & @10$\uparrow$ & sec$\downarrow$ \\
\midrule
GLUEMAP~\cite{pan2026gluemap} & 76.37 & 88.03 & 91.28 & 329 & 17.74 & 26.76 & 45.23 & 49.9 \\
COLMAP~\cite{schoenberger2016colmap} (LoMa-G) & 78.36 & 87.20 & 89.31 & 189 & \trd{59.42} & \trd{74.02} & \trd{86.42} & 14.4 \\
\mbox{VGGT-$\Omega$} + VGGSfM BA~\cite{wang2024vggsfm} & 40.46 & 69.87 & 79.64 & 126 & 44.45 & 61.31 & 77.88 & 27.1 \\
BLASt3R~\cite{leroy2026blast3r} & 54.59 & 74.92 & 80.53 & 21.8 & 58.61 & 73.37 & 86.05 & \trd{12.0} \\
\midrule
\mbox{VGGT-$\Omega$}~\cite{wang2026vggtomega} & 23.28 & 57.93 & 71.65 & 1.2 & 3.56 & 11.98 & 37.42 & 0.3 \\
DMap~\cite{dmap2026} (default) & \trd{86.97} & \trd{95.26} & \trd{97.13} & \trd{3.9} & \snd{66.33} & \snd{78.93} & \snd{89.33} & \snd{1.6} \\
DMap (high res.\@) & \fst{88.64} & \fst{95.93} & \fst{97.54} & 8.8 & -- & -- & -- & -- \\
\method{} (default) & 83.99 & 94.29 & 96.54 & \fst{1.5} & \fst{68.12} & \fst{80.09} & \fst{89.90} & \fst{0.5} \\
\method{} (high res.\@) & \snd{87.10} & \snd{95.42} & \snd{97.23} & \snd{1.7} & -- & -- & -- & -- \\
\bottomrule
\end{tabular}
\end{table}

\begin{table}[t]
\centering
\caption{\textbf{Camera trajectory accuracy.} Mean ATE RMSE (cm) with known or estimated intrinsics. We report our VGGT-$\Omega$ initialization and take other baselines from DMap~\cite{dmap2026}. RS denotes rolling-shutter correction.}
\label{tab:vid}
\scriptsize
\setlength{\tabcolsep}{5pt}
\begin{tabular}{@{}lccC@{}}
\toprule
 & \multicolumn{2}{c}{TUM RGB-D} & \multirow{2}{*}{ETH3D-SLAM$\downarrow$} \\
\cmidrule(lr){2-3}
Method & cal.$\downarrow$ & uncal.$\downarrow$ & \\
\midrule
DROID-SLAM~\cite{teed2021droid} & 3.8 & -- & -- \\
BLASt3R~\cite{leroy2026blast3r} & \trd{2.5} & \trd{3.0} & 1.2 \\
VidMap~\cite{pataki2026vidmap} & \trd{2.5} & \trd{3.0} & \trd{0.6} \\
\midrule
\mbox{VGGT-$\Omega$}~\cite{wang2026vggtomega} & 4.6 & 4.4 & 2.0 \\
DMap~\cite{dmap2026} & \snd{2.3} & \fst{2.2} & \snd{0.5} \\
\method{} & \fst{2.2} & \fst{2.2} & \fst{0.4} \\
\midrule
DMap + RS & 1.1 & 1.0 & -- \\
\method{} + RS & \textbf{0.9} & \textbf{0.7} & 0.4 \\
\bottomrule
\end{tabular}
\end{table}

\subsection{Refinement across Scenes and Scales}
\label{sec:exp:main}

\begin{figure*}[t]
\centering
\input{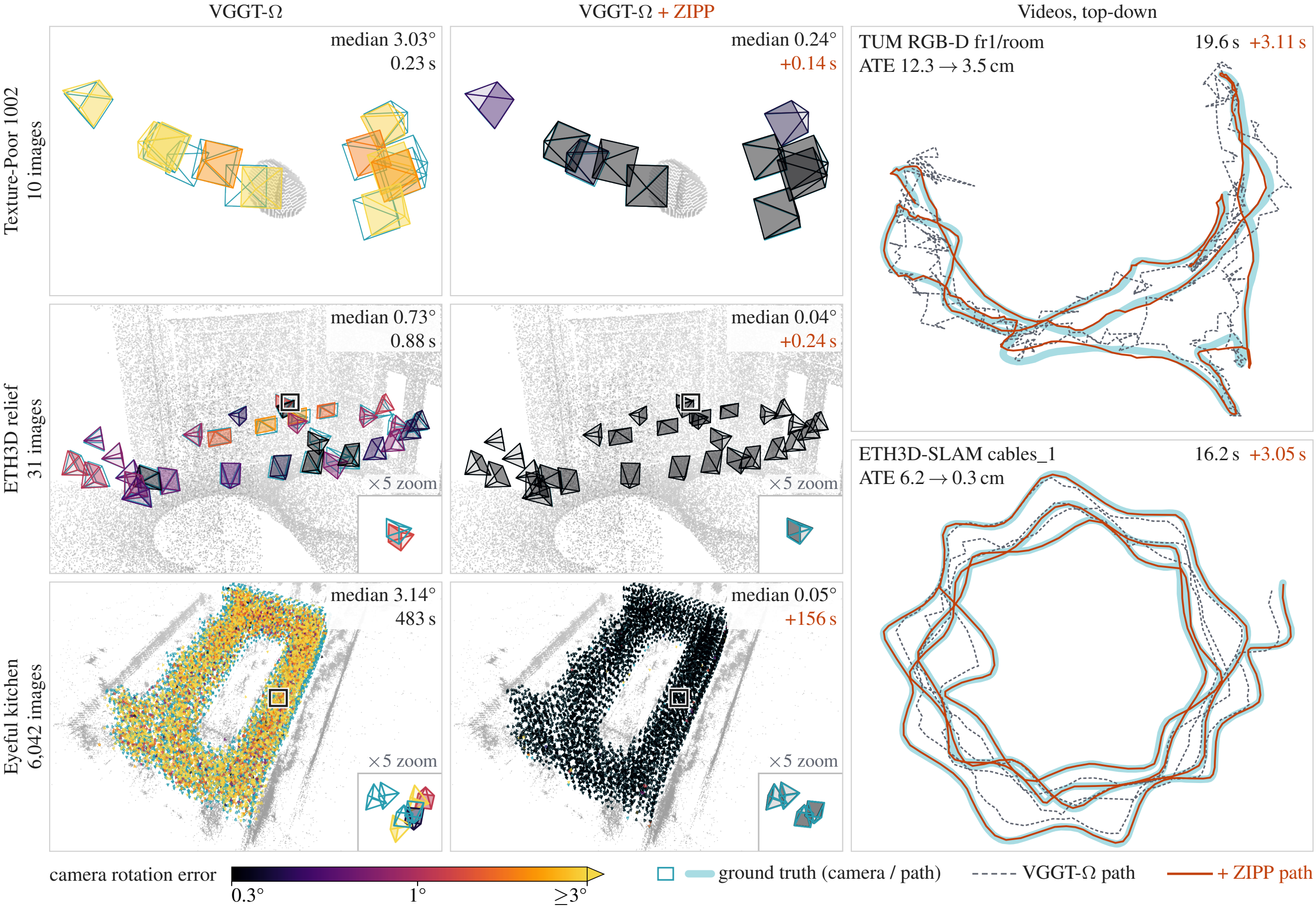}\vspace{-10pt}%
\caption{\textbf{Camera refinement across scenes and scales.}
\method reduces camera rotation errors in reconstructions ranging from 10 to 6,042 images (left) and improves camera trajectories on video sequences (right).
Camera colors and reported angles indicate individual and median rotation errors after similarity alignment.
Orange timings denote the time \method adds to the \mbox{VGGT-$\Omega$} prediction.}
\label{fig:qualitative}
\end{figure*}

\paragraph{Unordered images.}
\method substantially improves reconstruction accuracy with little additional computation (\cref{tab:main,fig:qualitative}). On Texture-Poor SfM, where each object is captured in just 5 to 20 images, \method raises pose AUC at 3$^\circ$ from 3.56 to 68.12, achieving the highest accuracy among all evaluated methods in only 0.5 seconds per reconstruction. On ETH3D, \method raises pose AUC at 1$^\circ$ from 23.28 to 87.10 in 1.7 seconds per scene, including the initial feed-forward reconstruction, compared with 88.64 in 8.8 seconds for DMap at the same resolution. \Cref{tab:eth3d} gives the full comparison.
With all settings fixed, \method also improves pose accuracy at every evaluated threshold on all 14 additional scenes from Tanks and Temples and IMC PhotoTourism~\cite{jin2021imc}, using SfM poses as reference (\cref{tab:supp:heldout}).

\paragraph{3D geometry.}
\method also improves the accuracy of the reconstructed 3D points. Evaluated against laser scans on 13 ETH3D scenes, it raises accuracy at 1\,cm from 40.0\% to 68.1\% and reduces the median point-to-surface distance from 1.47 to 0.57\,cm (\cref{tab:geometry}). Across five feed-forward models, \method reduces median projection errors from 1.9--4.8 to 0.14--0.20 pixels, with improvements for every model in all 13 scenes (\cref{fig:projcdf}).

\paragraph{Video sequences.}
\method recovers accurate camera trajectories with or without known intrinsics. On TUM RGB-D, \method reduces the mean trajectory error by about half, reaching 2.2\,cm in both settings (\cref{tab:vid}). Accounting for rolling shutter further reduces the error to 0.9\,cm with known intrinsics and 0.7\,cm with estimated intrinsics (\cref{supp:rs}). On ETH3D-SLAM, \method reduces trajectory error from 2.0 to 0.4\,cm. \Cref{tab:video} reports per-sequence results.

\paragraph{Large-scale reconstruction.}
Reusing image features across overlapping views allows \method to scale to thousands of images. On the outdoor Courthouse scene~\cite{knapitsch2017tanks}, \method refines a reconstruction of 1{,}106 images in just 12.9 seconds (\cref{tab:supp:time}), improving pose AUC at 1$^\circ$ from 1.6 to 71.3 against the reference COLMAP poses. On the 6,042-image Eyeful Tower kitchen scene, \method raises AUC at $1^\circ$ from 0.0 to 89.7 in 156 seconds of refinement, achieving the highest accuracy on both Eyeful Tower scenes among the methods in \cref{tab:eyeful}. \Cref{tab:supp:scaling} further compares accuracy and runtime with GLOMAP as the number of images grows.

\begin{table}[t]
\centering
\caption{\textbf{Large-scale reconstruction on Eyeful Tower.} We report pose AUC (\%) and total computation time. COLMAP and GLOMAP results are from FastMap~\cite{li2026fastmap}.}
\label{tab:eyeful}
\scriptsize
\setlength{\tabcolsep}{3pt}
\begin{tabular}{@{}lcccccC@{}}
\toprule
 & \multicolumn{3}{c}{apartment (3.8k)} & \multicolumn{3}{c}{kitchen (6.0k)} \\
\cmidrule(lr){2-4}\cmidrule(l){5-7}
Method & @1$\uparrow$ & @3$\uparrow$ & time$\downarrow$ & @1$\uparrow$ & @3$\uparrow$ & time$\downarrow$ \\
\midrule
COLMAP~\cite{schoenberger2016colmap} & \trd{21.9} & \trd{62.0} & -- & -- & -- & timeout \\
GLOMAP~\cite{pan2024glomap} & 18.2 & 50.5 & -- & \trd{14.4} & \trd{41.2} & -- \\
FastMap~\cite{li2026fastmap} & 6.4 & 45.5 & \trd{${\sim}$7.4\,h} & 4.6 & 38.1 & \trd{${\sim}$38\,h} \\
\midrule
\mbox{VGGT-$\Omega$}~\cite{wang2026vggtomega} & 0.1 & 3.0 & 268\,s & 0.0 & 2.5 & 483\,s \\
DMap~\cite{dmap2026} & \snd{70.2} & \snd{86.1} & \snd{765\,s} & \snd{85.9} & \snd{95.2} & \snd{1{,}167\,s} \\

\method & \fst{78.5} & \fst{88.0} & \fst{352\,s} & \fst{89.7} & \fst{95.9} & \fst{638\,s} \\
\bottomrule
\end{tabular}
\end{table}

\begin{figure}[t]
\centering
\includegraphics[width=\linewidth]{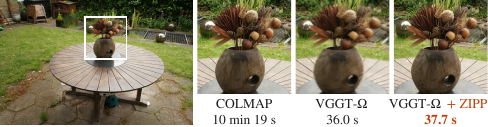}
\caption{\textbf{From 185 uncalibrated images to 3DGS in 37.7 seconds of computation.} Initializing 3DGS with \mbox{VGGT-$\Omega$} alone produces blurry renderings of the garden scene. \method adds just 1.7 seconds and achieves rendering quality comparable to COLMAP initialization, which is $16\times$ slower.}
\label{fig:nvs}
\end{figure}

\paragraph{Novel view synthesis.}
Fast and accurate 3D reconstruction benefits downstream applications such as novel view synthesis. With recent advances in 3D Gaussian splatting (3DGS)~\cite{kerbl2023gaussians}, scene optimization takes only tens of seconds, making SfM a major computational bottleneck. By initializing PERF-GS~\cite{scolari2026perfgs} with the cameras and sparse 3D points from \method, we reconstruct the garden scene of Mip-NeRF~360~\cite{barron2022mipnerf360} from 185 uncalibrated images in just 37.7 seconds of computation, while COLMAP requires over ten minutes for SfM alone (\cref{fig:nvs}). \method adds only 1.7 seconds to \mbox{VGGT-$\Omega$} yet raises novel-view PSNR from 22.71 to 27.07\,dB, within 0.20\,dB of COLMAP initialization (\cref{tab:supp:nvs}).

\subsection{Generalization across Reconstruction Methods}
\label{sec:exp:colmap}

\paragraph{Feed-forward models.}
\method operates directly on images and predicted geometry, requiring no access to the internal features of the reconstruction model. We train \method once using geometry predicted by \mbox{VGGT-$\Omega$} and apply the same network to reconstructions from eight different feed-forward models (\cref{tab:plugin}(a)). \method consistently improves all eight models on both datasets. On ETH3D, the gains range from 64 to 76 AUC points at 1$^\circ$. On Texture-Poor SfM, seven of the eight models reach an AUC between 65.2 and 68.1 at 3$^\circ$, despite all starting below 4.0.

\paragraph{Classical SfM.}
\method also improves reconstructions obtained through classical structure from motion. Since COLMAP provides only sparse 3D points, we first interpolate their depths at our query locations. On ETH3D, this simple initialization allows \method to improve pose AUC at 1$^\circ$ from 57.29 to 84.59, matching the accuracy of COLMAP's own bundle adjustment with all intrinsics optimized (84.68). \method performs even better when supplied with dense depth maps, as in our original feed-forward setting. Using MoGe-2~\cite{wang2025moge2} to predict monocular depth for each image and aligning its scale to the sparse COLMAP points further improves AUC to 86.66 (\cref{tab:plugin}(b)).

\paragraph{Fisheye cameras.}
The same feature network also generalizes to substantially different camera models. On TUM-VI~\cite{schubert2018tumvi}, we perform local alignment directly on raw grayscale images with a field of view of 195$^\circ$. Starting from COLMAP with interpolated depths, \method reduces the mean trajectory error from 0.63 to 0.33\,cm, outperforming COLMAP's own bundle adjustment (0.42\,cm) on all six sequences (\cref{tab:plugin}(b) and \cref{tab:supp:fisheye}).

\begin{table}[t]
\centering
\caption{\textbf{Generalization across reconstruction methods and camera models.} We use the same feature network to refine reconstructions from (a) eight feed-forward models and (b) COLMAP. We report pose AUC (\%) on ETH3D and Texture-Poor SfM and ATE (cm) on TUM-VI.}
\label{tab:plugin}
\scriptsize
\setlength{\tabcolsep}{3.3pt}
\begin{tabular*}{\linewidth}{@{\extracolsep{\fill}}lcccC@{}}
\toprule
\multicolumn{5}{c}{\textit{(a) Feed-forward reconstruction}}\\
\midrule
 & \multicolumn{2}{c}{ETH3D @1$\uparrow$} & \multicolumn{2}{c}{Texture-Poor @3$\uparrow$} \\
\cmidrule(lr){2-3}\cmidrule(l){4-5}
Model & initial & + \method & initial & + \method \\
\midrule
\mbox{VGGT-$\Omega$}~\cite{wang2026vggtomega} & 23.28 & \textbf{87.10} & 3.56 & \textbf{68.12} \\
VGGT~\cite{wang2025vggt} & 5.75 & \textbf{76.70} & 3.39 & \textbf{68.11} \\
$\pi^3$~\cite{wang2026pi3} & 8.48 & \textbf{84.73} & 2.76 & \textbf{67.59} \\
DVLT~\cite{dvlt2026} & 17.38 & \textbf{84.82} & 2.85 & \textbf{67.91} \\
DA3-G~\cite{lin2025da3} & 15.12 & \textbf{81.29} & 2.85 & \textbf{66.92} \\
DA3-L~\cite{lin2025da3} & 7.95 & \textbf{79.11} & 2.01 & \textbf{65.16} \\
ZipMap~\cite{zipmap2026} & 6.82 & \textbf{73.17} & 2.68 & \textbf{67.00} \\
MapAnything~\cite{keetha2026mapanything} & 3.24 & \textbf{75.52} & 0.52 & \textbf{54.03} \\
\bottomrule
\end{tabular*}
\par\smallskip
\begin{tabular*}{\linewidth}{@{\extracolsep{\fill}}lcC@{}}
\multicolumn{3}{c}{\textit{(b) Classical SfM}}\\
\midrule
 & ETH3D & TUM-VI fisheye (195$^\circ$)\\
Method & @1$\uparrow$ & ATE (cm)$\downarrow$ \\
\midrule
COLMAP~\cite{schoenberger2016colmap} & 57.29 & 0.63\\
+ BA (all intrinsics free) & 84.68 & 0.42\\
+ \method & 84.59 & 0.33\\
+ \method{}, mono.~depth & \textbf{86.66} & \textbf{0.32}\\
\bottomrule
\end{tabular*}
\end{table}

\begin{figure}[t]
\centering
\includegraphics[width=\linewidth]{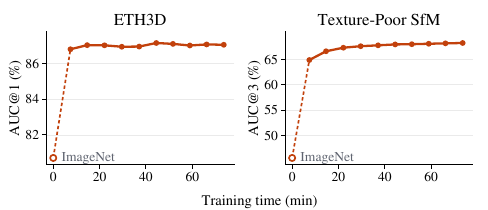}
\caption{\textbf{Local alignment requires little training.} Open circles denote off-the-shelf ImageNet features. Filled circles show performance every 1,000 steps during the 74-minute training run on a single GPU. On Texture-Poor SfM, the first 15 minutes account for 93\% of the improvement in pose AUC.}
\label{fig:traincost}
\end{figure}

\subsection{Ablation Studies}
\label{sec:exp:ablation}

\Cref{tab:ablation} evaluates the key design choices in correspondence estimation and bundle adjustment.

\begin{table}[t]
\centering
\caption{\textbf{Ablation studies.} Each variant changes one component of the full method. We report pose AUC on ETH3D, Texture-Poor SfM (TP), and the Eyeful Tower apartment, along with ATE on calibrated TUM RGB-D. N/A marks datasets with known intrinsics.}
\label{tab:ablation}
\scriptsize
\setlength{\tabcolsep}{1.8pt}
\begin{tabular*}{\linewidth}{@{\extracolsep{\fill}}lcccc@{}}
\toprule
& \multicolumn{3}{c}{Pose AUC (\%) $\uparrow$} & ATE (cm) $\downarrow$\\
\cmidrule(lr){2-4}\cmidrule(l){5-5}
\multirow{2}{*}{Variant} & ETH3D & TP & Eyeful & \multirow{2}{*}{TUM RGB-D}\\
& @1$^\circ$ & @3$^\circ$ & @1$^\circ$ &\\
\midrule
\multicolumn{5}{@{}l}{\textbf{Correspondence estimation}}\\
\quad No coarse alignment & 86.91 & 17.51 & 74.95 & 2.24\\
\quad Center descriptor only & 71.90 & 19.83 & -- & --\\
\quad ImageNet features & 80.71 & 45.56 & -- & --\\
\midrule
\multicolumn{5}{@{}l}{\textbf{Bundle adjustment}}\\
\quad No confidence weighting & 82.51 & 65.18 & 62.60 & \textbf{2.09}\\
\quad Fixed predicted intrinsics & 39.71 & N/A & 0.01 & N/A\\
\quad No re-alignment & 86.29 & 66.86 & 72.99 & 2.17\\
\midrule
\method (full) & \textbf{87.10} & \textbf{68.12} & \textbf{78.52} & 2.21\\
\bottomrule
\end{tabular*}
\end{table}

\paragraph{Coarse alignment.}
The benefit of coarse alignment depends on the initial projection error. On ETH3D, where most projections already lie close to their true correspondences (\cref{tab:supp:errother}), fine alignment alone achieves 86.91 AUC at $1^\circ$, compared with 87.10 for the full method. On Texture-Poor SfM, coarse alignment raises AUC at $3^\circ$ from 17.51 to 68.12. Coarse alignment also substantially improves robustness to camera initialization errors (\cref{tab:supp:reach}).

\paragraph{Local context.}
Features surrounding the query pixel are crucial for accurate alignment, particularly in weakly textured scenes. Using a $7\times7$ sampling grid instead of the center descriptor alone raises pose AUC from 71.90 to 87.10 on ETH3D and from 19.83 to 68.12 on Texture-Poor SfM.

\paragraph{Feature learning.}
With the initial geometry guiding the search, even off-the-shelf ImageNet features raise pose AUC from 23.28 to 80.71 on ETH3D and from 3.56 to 45.56 on Texture-Poor SfM. Training for local alignment brings the largest gain on weakly textured objects, where AUC reaches 68.12. Most of this gain comes in the first 15 minutes (\cref{fig:traincost}). Training our feature network takes 74 minutes on a single GPU, compared with the 196 GPU-hours reported for DMap's multi-view matching decoder~\cite{dmap2026}.

\paragraph{Bundle adjustment.}
All three components matter most on the large-scale Eyeful Tower apartment. Confidence weighting improves pose AUC at $1^\circ$ by 4.6 points on ETH3D and by 15.9 points on the apartment, and re-alignment with the updated geometry adds 0.8 and 5.5 points, respectively. Jointly refining the predicted intrinsics is essential, as fixing them reduces AUC to 39.71 and 0.01.

\section{Conclusion}
\label{sec:conclusion}
\looseness=-1 We show that the geometry predicted by feed-forward models is often accurate enough to reduce correspondence estimation to a local alignment problem. With this geometric prior, a small CNN applied independently to each image suffices to establish precise correspondences for bundle adjustment. On ETH3D, \method achieves nearly identical pose accuracy to dense two-view matching while estimating correspondences over $300\times$ faster. Without retraining, \method improves all eight feed-forward models we evaluate as well as classical SfM reconstructions, across scenes ranging from individual objects to large environments captured in thousands of images.

\paragraph{Limitations and future work.}\label{sec:exp:limits}
\method relies on the initial geometry to bring corresponding points within the local search range. Large camera errors or incorrect registrations can violate this assumption, as illustrated by our sensitivity analysis (\cref{supp:reach}). Adapting the search range to the uncertainty of the initial geometry could extend refinement to less accurate initializations.

\clearpage
\noindent\textbf{Acknowledgments.} This work was partially supported by JST Moonshot R\&D Grant Number JPMJPS2011 and by the New Energy and Industrial Technology Development Organization (NEDO) under project JPNP26007.

{
    \small
    \bibliographystyle{ieeenat_fullname}
    \bibliography{main}
}

\appendix
\crefalias{section}{appendix}\crefalias{subsection}{appendix}
\setcounter{figure}{0}\setcounter{table}{0}\setcounter{equation}{0}
\renewcommand{\thefigure}{S\arabic{figure}}\renewcommand{\thetable}{S\arabic{table}}\renewcommand{\theequation}{S\arabic{equation}}
\renewcommand{\theHfigure}{S\arabic{figure}}\renewcommand{\theHtable}{S\arabic{table}}\renewcommand{\theHequation}{S\arabic{equation}}
\section{Initial and Refined Geometry}
\label{supp:errstruct}
\par\noindent\begin{minipage}{\columnwidth}
\centering
\includegraphics[width=\linewidth]{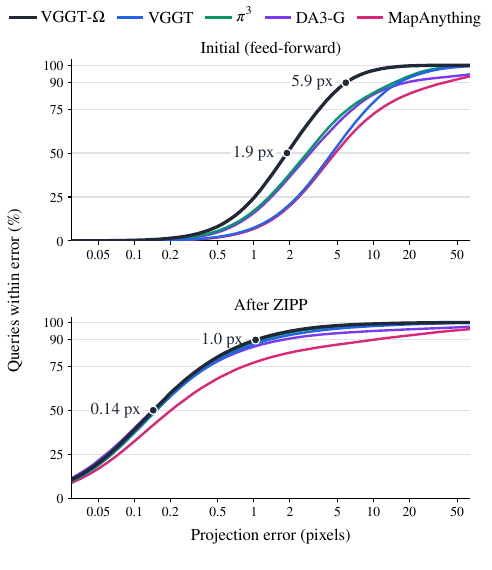}
\captionof{figure}{\textbf{Projection errors before and after ZIPP.} We plot the cumulative distribution of projection errors on ETH3D for five feed-forward models. For \mbox{VGGT-$\Omega$}, the median error drops from 1.9 to 0.14 pixels and the 90th percentile from 5.9 to 1.0 pixels.}
\label{fig:projcdf}
\end{minipage}\par\medskip
\subsection{Projection accuracy}
To assess the accuracy of the initial and refined geometry, we project each query pixel into another view using the estimated cameras and depth and measure its distance to the ground-truth correspondence. For each model, we evaluate the same queries and image pairs before and after refinement on the 13 ETH3D scenes with publicly available ground-truth depth.

\textbf{Initial projections are already close to their true correspondences.} Across five feed-forward models, the median projection error ranges from 1.9 to 4.8 pixels (\cref{tab:supp:errother}). Even before coarse alignment, over 90\% of the projections from every model fall within the search range of fine alignment at the default resolution.

\textbf{\method brings all five models to subpixel median accuracy.} Despite substantial differences in initialization, their median projection errors fall within a narrow range of 0.14 to 0.20 pixels after refinement (\cref{fig:projcdf}). \method reduces the median error for every model in all 13 scenes.

We use the ETH3D high-resolution setting and measure errors on the \mbox{$624\times416$} input grid. We pool queries from pairs with at least 20 valid correspondences, yielding 1.3 million valid queries across 8,106 directed pairs for \mbox{VGGT-$\Omega$}.

\begin{table}[!htbp]
\centering
\caption{\textbf{Initial and refined projection errors on ETH3D.} Median and 90th percentile (P90) use Euclidean distance in pixels. \emph{In range} denotes the percentage of initial projections within the default fine alignment search range of $\pm45$ pixels along each axis.}
\label{tab:supp:errother}
\scriptsize
\setlength{\tabcolsep}{2pt}
\begin{tabular*}{\linewidth}{@{\extracolsep{\fill}}lrrrrr@{}}
\toprule
 & \multicolumn{3}{c}{Initial} & \multicolumn{2}{c}{Refined} \\
\cmidrule(lr){2-4}\cmidrule(l){5-6}
Model & Median & P90 & In range (\%) & Median & P90\\
\midrule
\mbox{VGGT-$\Omega$} & 1.89 & 5.87 & 99.95 & 0.14 & 1.03\\
VGGT & 4.51 & 16.20 & 98.85 & 0.15 & 1.32\\
$\pi^3$ & 2.79 & 14.79 & 99.19 & 0.15 & 1.13\\
DA3-G & 2.96 & 18.40 & 93.81 & 0.14 & 1.71\\
MapAnything & 4.79 & 38.40 & 91.88 & 0.20 & 9.73\\
\bottomrule
\end{tabular*}
\end{table}

\subsection{Robustness to initialization errors}
\label{supp:reach}
Despite substantial differences in initial projection accuracy, the error distributions of all five models become remarkably similar in the subpixel range after refinement (\cref{fig:projcdf}). This consistency demonstrates \method's robustness to variations in initialization. To further test this robustness, we rotate each predicted camera about a random axis through its center. We compare the full \method pipeline with a variant that skips coarse alignment and starts fine alignment directly from the initial projections (\cref{tab:supp:reach}).

\textbf{Coarse alignment substantially extends the range of initialization errors that \method can correct.} On ETH3D, both variants perform comparably without additional perturbations. With $16^\circ$ of added rotation, however, the full method retains 73.50 AUC at $1^\circ$, compared with just 1.59 for fine alignment alone. On Texture-Poor SfM, where the initial reconstruction is less accurate, coarse alignment is essential even without additional perturbations, raising AUC at $3^\circ$ from 17.02 to 68.77. Both variants degrade under sufficiently large rotations.

\begin{table}[!htbp]
\centering
\caption{\textbf{Robustness to camera rotation.} Pose AUC (\%) at default resolution on 25 ETH3D scenes and 112 Texture-Poor SfM image sets. Coarse alignment enables \method to recover from substantially larger rotation errors.}
\label{tab:supp:reach}
\scriptsize
\setlength{\tabcolsep}{2pt}
\begin{tabular*}{\linewidth}{@{\extracolsep{\fill}}rrrrr@{}}
\toprule
 & \multicolumn{2}{c}{ETH3D @1$^\circ$} & \multicolumn{2}{c}{TP @3$^\circ$}\\
\cmidrule(lr){2-3}\cmidrule(l){4-5}
Rotation & Fine only & Full \method & Fine only & Full \method\\
\midrule
$0^\circ$ & 84.21 & 84.13 & 17.02 & 68.77\\
$4^\circ$ & 83.13 & 84.17 & 5.88 & 67.75\\
$8^\circ$ & 52.35 & 82.64 & 1.39 & 55.44\\
$16^\circ$ & 1.59 & 73.50 & 0.34 & 7.73\\
$24^\circ$ & 0.53 & 44.31 & 0.08 & 2.15\\
$32^\circ$ & 0.20 & 12.91 & 0.04 & 1.10\\
\bottomrule
\end{tabular*}
\end{table}

\section{Implementation Details}
\label{supp:impl}
\subsection{Network architecture and training}
\label{supp:net}
\paragraph{Network architecture.}
A single CNN extracts a pyramid of 64-dimensional descriptors from each image. The same descriptors support matching, subpixel localization, and confidence estimation. Following RoMa~\cite{edstedt2024roma}, we use the first 12 convolutional layers of an ImageNet-pretrained VGG19-BN as our encoder. We obtain the coarsest features at stride 16 by applying $2\times2$ average pooling to the output of the fourth block. At each finer level, the decoder~\cite{lin2017fpn} adds a $1\times1$ projection of the encoder features to the bilinearly upsampled features from the preceding level. A $3\times3$ convolution, ReLU, $1\times1$ projection, and L2 normalization produce the descriptors at each level.

\paragraph{Training data.}
We sample equally from three datasets comprising 145 MegaDepth scenes~\cite{li2018megadepth}, 1,174 CO3D v2 sequences~\cite{reizenstein2021co3d}, and 24 ScanNet++ scenes~\cite{yeshwanth2023scannetpp}. We exclude all validation and evaluation scenes, including MegaDepth-1500 and IMC-2021~\cite{jin2021imc}, as well as 29 low-quality MegaDepth scenes. Each training step uses 3 to 8 views with 160 queries per view. By default, we extract features at the input resolution of the feed-forward model. For sufficiently large images, we double the input resolution for the two finest pyramid levels. Among our training datasets, only ScanNet++ provides images at this resolution.

\paragraph{Training correspondences.}
We perturb ground-truth correspondences to simulate initial projection errors. A frozen \mbox{VGGT-$\Omega$} provides the local geometry used to project the surrounding samples, as in \cref{sec:dm}. For coarse alignment, we apply a shared displacement to each image pair and an independent offset to each query. For fine alignment, we perturb each query independently, allocating 60\% of the queries to initial alignment and 40\% to re-alignment. For initial fine alignment, we choose between the two radii in \cref{tab:supp:constants} with equal probability to expose the network to both small and large projection errors. At each stage, we sample offsets uniformly within the corresponding disk.

\paragraph{Training objective.}
Our training loss consists of three terms.
\begin{equation}
\mathcal L=0.5\,\mathcal L_{\mathrm{match}}+\mathcal L_{\mathrm{loc}}+0.2\,\mathcal L_{\mathrm{conf}}.
\label{eq:loss}
\end{equation}
\noindent\emph{Matching.} We encourage the correct displacement to receive the highest probability within each search window. At each fine level $\ell$, we convert matching costs into probabilities using $\operatorname{softmax}(-C_{ij}^{\ell}/\tau_\ell)$, with a learned temperature initialized to 0.05. We distribute the target probability bilinearly among the four cells surrounding the ground-truth correspondence. We apply cross-entropy supervision throughout both coarse and fine alignment, considering only ground-truth correspondences within each search window.

\noindent\emph{Localization.} To achieve subpixel accuracy, we directly penalize the distance between the estimated correspondence and its ground-truth location. During training, we compute intermediate displacements as probability-weighted averages over candidates. At the final level, we use the same parabolic interpolation as at inference. We supervise both intermediate and final estimates, giving the final estimate twice the weight of each intermediate estimate.
\[
\mathcal L_{\mathrm{loc}}=\rho_{\mathrm C}(\|\mathbf e\|)+\tfrac12\sum_{\ell}\rho_{\mathrm C}(\|\mathbf e_\ell\|).
\]
Here, $\mathbf e=\ume-\utr$ and $\mathbf e_\ell$ denote the final and intermediate localization errors, respectively. We use the generalized Charbonnier loss~\cite{barron2019robust} with $\alpha=0.5$ and a scale of 0.26 pixels, clipping errors at 8 pixels.

\noindent\emph{Confidence.} We learn to estimate correspondence confidence directly from the matching cost, without explicit confidence labels. We model the ground-truth correspondence as a Gaussian centered at the estimated location, with precision $\boldsymbol\Lambda$ derived from the curvature of the matching cost (\cref{sec:dm}). For matches with localization errors below 4 pixels, we minimize the negative log-likelihood,
\[
\mathcal L_{\mathrm{conf}}=\tfrac12\big(\mathbf e^\top\boldsymbol\Lambda\mathbf e-\log\det\boldsymbol\Lambda\big).
\]
This encourages sharp cost minima for accurately localized matches and broader minima for uncertain ones.

\paragraph{Optimization.}
We train the feature network for 10,000 steps using AdamW~\cite{loshchilov2019adamw}, with peak learning rates of $10^{-5}$ for the encoder and $10^{-4}$ for the decoder and learned temperatures. We freeze batch normalization and use a cosine learning rate schedule with 300 warm-up steps. We evaluate the exponential moving average of the network weights. Training takes 74 minutes on a single NVIDIA RTX PRO 6000.
\begin{table}[tbp]
\centering
\caption{\textbf{Search ranges and training perturbations.} Search radii are measured in feature cells at each stride. For fine alignment, perturbation radii use feature cells at stride 8. For re-alignment, we measure offsets in pixels after scaling the long side to 518 pixels.}
\label{tab:supp:constants}
\footnotesize
\setlength{\tabcolsep}{1pt}
\begin{tabular*}{\linewidth}{@{\extracolsep{\fill}}lcc@{}}
\toprule
Alignment stage & Search radius & Perturbation radius \\
\midrule
Shared displacement ($s{=}16$) & 13 & 9.75 cells \\
Individual refinement ($s{=}16$) & 2 & 2 cells \\
Fine alignment ($s{=}8,4,2,1$) & 3 & 1.85 or 4.3 cells \\
Re-alignment ($s{=}2,1$) & 3 & 6 pixels \\
\bottomrule
\end{tabular*}
\end{table}

\subsection{Coarse-to-fine alignment}
\label{supp:meas}\label{supp:shared}
\paragraph{Query sampling and view selection.}
We sample 588 query pixels per image at the centers of a $28\times21$ grid covering the central 95\% of each image along both axes. Following DMap~\cite{dmap2026}, we use the initial geometry to select overlapping views without image retrieval. For each source image, we consider up to 256 nearby views based on the distance between their median predicted 3D points, favoring similar viewing directions. We project a $24\times24$ grid in both directions and define overlap as the smaller of the two visible fractions, allowing a 10\% depth tolerance for occlusion. We retain up to 64 views with the highest overlap above 2\% and sample up to 32 target views in proportion to their edge leverage scores in the overlap graph~\cite{spielman2011sparsification}. We evaluate isolated views at their initial poses.

\paragraph{Shared displacement.}
Much of the initial projection error is shared across points in an image pair. To quantify this effect, we compute the median displacement from the initial projections to their ground-truth correspondences along each image axis. For \mbox{VGGT-$\Omega$} on ETH3D, applying this single translation per pair reduces the median projection error from 1.9 to 0.9 pixels. At inference, \method estimates the shared displacement from image features alone by aggregating votes across queries (\cref{eq:pairprior}) with a softmax temperature of 0.02.

\paragraph{Search range.}\label{supp:pixelunit}
At each fine level, we compare features on a $7\times7$ sampling grid with a spacing of four feature cells. We search up to three cells along each axis around the previous estimate (\cref{tab:supp:constants}). At default resolution, these small windows together cover up to $3\times(8+4+2+1)=45$ input pixels per axis. Coarse alignment extends this range by correcting the shared displacement and refining each projection individually before fine alignment.

\subsection{Subpixel localization and confidence}
\label{supp:laplace}
\paragraph{Subpixel localization.}
\method obtains both subpixel correspondences and their confidence directly from the local matching costs. At each pyramid level, we fit a parabola through the minimum sampled cost and its two neighbors along each image axis. The vertex provides a continuous estimate of the correspondence location along that axis.

\paragraph{Correspondence confidence.}
While the curvature of the matching cost indicates how precisely a match can be localized, the minimum cost indicates how well the features agree at that location. A sharp minimum can still correspond to a poor match if its cost is high. We therefore estimate confidence using both quantities.

For unit descriptors, cosine distance equals half the squared Euclidean distance. We use twice the minimum matching cost $C_{ij}^{\min}$ from \cref{eq:cost} as a proxy for the residual variance and normalize the local curvature accordingly~\cite{kanazawa2001covariance,zeisl2009uncertainty},
\begin{equation}
\boldsymbol\Lambda_{ij}=\frac{\mathbf H_{ij}}{2\max(C_{ij}^{\min},\epsilon)}.
\label{eq:supp:precision}
\end{equation}
Here, $\mathbf H_{ij}$ is the Hessian of the matching cost at the finest pyramid level, and $\epsilon=10^{-4}$ ensures numerical stability. The resulting precision matrix determines the confidence weight $w_{ij}=\sqrt{\det\boldsymbol\Lambda_{ij}}$ used in bundle adjustment (\cref{eq:info}).

\paragraph{Confidence evaluation.}
We evaluate whether combining curvature and minimum cost provides a more reliable estimate of correspondence uncertainty than either quantity alone. We measure the localization error perpendicular to the ground-truth epipolar line and compare it with the predicted standard deviation in the same direction. On ETH3D, the Spearman rank correlation reaches 0.72 using both quantities, compared with 0.64 for curvature alone and 0.36 for minimum cost alone. These results show that both the sharpness of the minimum and the quality of the match help rank correspondences by uncertainty.

\subsection{Bundle adjustment}
\label{supp:ba}
\paragraph{Camera models.}
We optimize one pose per image and share intrinsics across images captured by the same camera. When intrinsics are unknown, we optimize the focal length and, for cameras shared across multiple images, the principal point. We additionally estimate radial and tangential distortion for unrectified perspective images and use the Kannala--Brandt model~\cite{kannala2006generic} for fisheye images. When calibration is provided, we keep the intrinsics fixed. We represent depth along the optical axis for perspective cameras and as distance along the viewing ray for fisheye cameras.

\paragraph{Optimization.}
Each query pixel contributes a single depth variable that can be eliminated independently. We exploit this structure to solve \cref{eq:ba} efficiently on the GPU using Levenberg--Marquardt, eliminating the depth variables through the Schur complement and solving the reduced camera system by sparse Cholesky factorization. We express reprojection errors in image coordinates rescaled to a long side of 518 pixels, allowing us to use the same Cauchy scale of one pixel across resolutions. We use a weak log-depth prior with $\sigma_z=2.5$.

\paragraph{Re-alignment with refined geometry.}
Bundle adjustment updates the depth of each query pixel, whereas local alignment also requires the depths of its surrounding samples. We rescale these depths by the ratio of the refined query depth to its initial depth. This preserves the relative depth structure within each sampling grid without introducing additional optimization variables. We then reproject the samples using the updated cameras and repeat alignment at the two finest pyramid levels before the second round of bundle adjustment.

\paragraph{Rolling shutter.}\label{supp:rs}
In rolling-shutter cameras, different image rows are captured at different times, so camera motion during readout introduces additional reprojection errors. We estimate one readout time per camera during bundle adjustment and recover the camera's angular and linear velocities from neighboring poses. We use these velocities to correct both source and target observations according to their respective exposure times. We update the readout time with a single Gauss--Newton step at each bundle adjustment iteration and use the resulting estimate during re-alignment.

\section{Experimental Protocol}
\label{supp:protocol}
\subsection{Input resolution and camera models}
\paragraph{Input resolution.}
\Cref{tab:supp:protocol} summarizes the input resolutions and camera settings we use following DMap~\cite{dmap2026}. We use the 512-pixel \mbox{VGGT-$\Omega$} checkpoint with its standard preprocessing, which preserves image aspect ratios. By default, \method extracts all five feature levels at the input resolution of the feed-forward model. For high-resolution refinement, we recompute the two finest levels at twice this resolution, leaving the initial reconstruction unchanged.

\paragraph{Large image sets.}
For image sets larger than 100 views, we run \mbox{VGGT-$\Omega$} in chunks of up to 100 images. Following DMap~\cite{dmap2026}, we align each chunk to the first through a similarity transform estimated from shared views. We select these anchor views by farthest-point sampling on image descriptors and estimate the transform from their predicted depths.

\paragraph{Camera models.}
We keep known intrinsics fixed and jointly refine unknown intrinsics with camera poses and 3D points. We estimate separate intrinsics for each camera ID on ETH3D and Eyeful Tower and share a single set of intrinsics across each uncalibrated video sequence.

\begin{table}[tbp]
\centering
\caption{\textbf{Input resolutions and camera settings.} We report the input resolution (height $\times$ width) for the two finest alignment levels. The radial--tangential model includes two radial and two tangential distortion coefficients.}
\label{tab:supp:protocol}
\scriptsize
\setlength{\tabcolsep}{2pt}
\begin{tabular*}{\linewidth}{@{\extracolsep{\fill}}lcl@{}}
\toprule
Dataset & Alignment resolution & Camera settings\\
\midrule
ETH3D (default) & $416\times624$ & Pinhole\\
ETH3D (high res.\@) & $832\times1248$ & Pinhole\\
Texture-Poor SfM & $512\times512$ & Known intrinsics\\
TUM RGB-D (cal.) & $448\times592$ & Known intrinsics\\
TUM RGB-D (uncal.) & $448\times592$ & Radial--tangential\\
ETH3D-SLAM & $400\times656$ & Known intrinsics\\
Eyeful Tower & $624\times416$ & Radial--tangential\\
\bottomrule
\end{tabular*}
\end{table}

\subsection{Evaluation and runtime measurement}
\paragraph{Relative pose accuracy.}
Following prior work~\cite{sarlin2020superglue}, we report relative pose AUC at different angular thresholds, using the larger of the rotation and translation direction errors for each image pair. We average the results over scenes or image sets.

\paragraph{Camera trajectory accuracy.}
Following prior work~\cite{leroy2026blast3r,dmap2026}, we process every fourth frame and linearly interpolate the camera centers of the remaining frames. We report the root mean squared absolute trajectory error (ATE) after similarity alignment, using RGB frames with a reference pose within 80\,ms.

\paragraph{Runtime measurement.}
Correspondence estimation includes view selection, feature extraction, and both alignment rounds. Refinement also includes both bundle adjustment solves and pipeline overhead. We divide scene times by the number of images for per-image results. We report median runtimes over three runs, except for the baselines in \cref{tab:measswap} and the Texture-Poor SfM, Eyeful Tower, and Courthouse results in \cref{tab:supp:time}, which we time once.

\begin{table}[!htbp]
\centering
\caption{\textbf{Runtime breakdown in seconds per reconstruction.} Compute includes \mbox{VGGT-$\Omega$} initialization and \method refinement. The last column also includes image decoding. Across all settings shown, refinement takes less time than the initial feed-forward reconstruction.}
\label{tab:supp:time}
\scriptsize
\setlength{\tabcolsep}{1pt}
\begin{tabular*}{\linewidth}{@{\extracolsep{\fill}}lrrrrrr@{}}
\toprule
 & \multicolumn{1}{c}{Init.} & \multicolumn{3}{c}{\method refinement} & \multicolumn{2}{c}{Total time}\\
\cmidrule(lr){2-2}\cmidrule(lr){3-5}\cmidrule(l){6-7}
Dataset & VGGT-$\Omega$ & Corr. & BA & Total & Compute & + Decode\\
\midrule
ETH3D (default) & 1.181 & 0.189 & 0.083 & 0.275 & 1.456 & 2.646\\
ETH3D (high res.\@) & 1.183 & 0.417 & 0.082 & 0.502 & 1.685 & 2.873\\
TP & 0.301 & 0.076 & 0.085 & 0.164 & 0.465 & 0.658\\
TUM (cal.) & 13.337 & 1.834 & 0.417 & 2.265 & 15.601 & 18.926\\
TUM (uncal.) & 13.355 & 1.847 & 0.806 & 2.658 & 16.013 & 19.614\\
ETH3D-SLAM & 10.075 & 1.580 & 0.339 & 1.925 & 12.000 & 14.437\\
Apartment & 268.3 & 62.1 & 21.3 & 83.5 & 351.7 & 392.5\\
Kitchen & 482.5 & 126.5 & 29.2 & 155.8 & 638.3 & 704.4\\
Courthouse & 66.1 & 9.3 & 3.6 & 12.9 & 79.0 & 88.5\\
\bottomrule
\end{tabular*}
\end{table}

\subsection{Matcher configurations}
\label{supp:matchers}
\paragraph{Input resolution.}
For \cref{tab:measswap}, we resize images for SuperPoint + LightGlue, K2S, and RoMa~v2 to a maximum long side of 1,600 pixels without upsampling. RoMa~v2 performs matching internally at 800 and 1,280 pixels. LoMa-G detects keypoints at 1,024 pixels and extracts descriptors at $784\times784$.

\paragraph{Correspondences and confidence.}
For RoMa~v2, we sample dense correspondences at the same query pixels as \method, retain matches with predicted overlap above 0.05, and use their predicted precision. For sparse matchers, we assign uniform confidence and apply two-view geometric verification~\cite{sarlin2019hloc} on ETH3D. We omit verification on Texture-Poor SfM, where it reduces accuracy.

\section{Additional Experiments}
\subsection{Local alignment with an existing matcher}
\label{supp:seeded}
We replace the coarse matches of RoMa~v2~\cite{edstedt2025romav2} with projected displacements interpolated onto a dense grid, retaining its pretrained refiner, overlap threshold, and precision weights. On ETH3D, the refiner achieves 86.56 AUC at $1^\circ$ at both 800 and 1,280 pixels, close to the full matcher's 87.09 (\cref{tab:measswap}). On Texture-Poor SfM, AUC at $3^\circ$ drops from 65.91 to 35.64. As in \cref{tab:ablation}, projections alone suffice to initialize local refinement on ETH3D, while larger errors on Texture-Poor SfM call for coarse alignment.

Removing global matching alone does not guarantee efficient refinement. On ETH3D at high resolution, the RoMa~v2 refiner initialized from geometric projections takes 4.55~s per image, compared with 3.46~s for the full matcher. The full matcher computes bidirectional correspondences once and reuses them across both rounds of bundle adjustment, whereas the refiner must run again in both directions after the first round to incorporate the updated geometry. \method also updates its correspondences, but does so by locally aligning features extracted only once per image.

\subsection{Generalization and scalability}
\label{supp:heldout}
\paragraph{Generalization to unseen scenes.}
\method consistently improves reconstruction accuracy on new datasets without retraining or parameter tuning. We evaluate five scenes from Tanks and Temples~\cite{knapitsch2017tanks} and nine from IMC PhotoTourism~\cite{jin2021imc}, using SfM reconstructions as reference. \method improves pose accuracy at every evaluated threshold on all 14 scenes (\cref{tab:supp:heldout}), raising AUC at $1^\circ$ from 29.63 to 80.84 on Tanks and Temples and from 8.07 to 46.03 on IMC PhotoTourism.
\begin{table}[!htbp]
\centering
\caption{\textbf{Generalization to unseen scenes.} We report pose AUC (\%) over all image pairs. We estimate intrinsics independently for each image in IMC PhotoTourism.}
\label{tab:supp:heldout}
\scriptsize
\setlength{\tabcolsep}{3pt}
\begin{tabular*}{\linewidth}{@{\extracolsep{\fill}}llcccc@{}}
\toprule
Set & Method & @1$\uparrow$ & @3$\uparrow$ & @5$\uparrow$ & @10$\uparrow$ \\
\midrule
Tanks and Temples & \mbox{VGGT-$\Omega$} & 29.63 & 70.42 & 81.60 & 90.50 \\
 & \quad + \method & \textbf{80.84} & \textbf{93.49} & \textbf{96.08} & \textbf{98.03} \\
IMC PhotoTourism & \mbox{VGGT-$\Omega$} & 8.07 & 36.51 & 51.58 & 68.85 \\
 & \quad + \method & \textbf{46.03} & \textbf{71.94} & \textbf{80.47} & \textbf{88.69} \\
\bottomrule
\end{tabular*}
\end{table}

\paragraph{Scaling with image count.}\label{supp:scaling}
We compare \mbox{VGGT-$\Omega$} + \method with GLOMAP~\cite{pan2024glomap} on progressively larger subsets of the two Eyeful Tower scenes (\cref{tab:supp:scaling}). We initialize GLOMAP with ground-truth intrinsics and distortion parameters, which it refines during bundle adjustment. Our pipeline estimates these parameters directly from images.

Our pipeline scales more efficiently than GLOMAP as the number of images increases. On kitchen, the speedup grows from $3.3\times$ at 100 images to $18.8\times$ at 6,042 images, with higher pose accuracy at every scale. On apartment, our pipeline achieves comparable accuracy while running $7.0\times$ faster on 3,804 images.

\begin{table}[!htbp]
\centering
\caption{\textbf{Scaling with image count on Eyeful Tower.} We report pose AUC (\%) and runtime in seconds, including image decoding for both pipelines. Speedup is relative to GLOMAP.}
\label{tab:supp:scaling}
\scriptsize
\setlength{\tabcolsep}{2pt}
\begin{tabular*}{\linewidth}{@{\extracolsep{\fill}}rrrrrrrr@{}}
\toprule
&\multicolumn{3}{c}{VGGT-$\Omega$ + \method}&\multicolumn{3}{c}{GLOMAP (GT init.)}&\\
\cmidrule(lr){2-4}\cmidrule(lr){5-7}
Images & @1$\uparrow$ & @3$\uparrow$ & Time$\downarrow$ & @1$\uparrow$ & @3$\uparrow$ & Time$\downarrow$ & Speedup$\uparrow$\\
\midrule
\multicolumn{8}{@{}l}{\textbf{Apartment}}\\
100 & 64.3 & 81.4 & 6.5 & 51.3 & 65.5 & 16.4 & $2.5\times$\\
250 & 67.5 & 82.5 & 18.7 & 65.6 & 75.6 & 57.8 & $3.1\times$\\
500 & 73.3 & 83.7 & 39.7 & 69.4 & 79.0 & 184.2 & $4.6\times$\\
1,000 & 73.6 & 83.6 & 80.3 & 71.7 & 81.0 & 413.9 & $5.2\times$\\
2,000 & 77.0 & 87.7 & 182.8 & 76.2 & 85.6 & 1,127 & $6.2\times$\\
3,804 & 78.5 & 88.0 & 392.5 & 78.6 & 87.8 & 2,750 & $7.0\times$\\
\midrule
\multicolumn{8}{@{}l}{\textbf{Kitchen}}\\
100 & 61.8 & 84.3 & 6.5 & 50.2 & 66.3 & 21.4 & $3.3\times$\\
250 & 82.6 & 92.2 & 18.8 & 78.3 & 85.8 & 85.8 & $4.6\times$\\
500 & 85.8 & 93.8 & 38.8 & 80.3 & 87.8 & 265.1 & $6.8\times$\\
1,000 & 88.0 & 95.0 & 80.4 & 81.4 & 88.4 & 478.2 & $5.9\times$\\
2,000 & 89.5 & 95.5 & 181.5 & 84.3 & 90.0 & 1,481 & $8.2\times$\\
4,000 & 89.8 & 95.8 & 428.3 & 86.3 & 91.8 & 5,555 & $13.0\times$\\
6,042 & 89.7 & 95.9 & 704.4 & 85.5 & 90.6 & 13,218 & $18.8\times$\\
\bottomrule
\end{tabular*}
\end{table}

\subsection{3D geometry}
\label{supp:geometry}
We evaluate reconstructed 3D points against laser scans of 13 ETH3D scenes (\cref{tab:geometry}). To measure the effect of refinement, we compare the points at the same 588 query pixels per image before and after refinement. We align the estimated camera centers to the reference reconstruction using a similarity transform followed by rigid ICP.

To isolate the improvement in depth, we reconstruct the points at the same pixels using ground-truth cameras and a single depth scale per scene. At high resolution, \method raises accuracy at 1\,cm from 41.7\% to 72.4\% and reduces the median point-to-surface distance from 1.49 to 0.49\,cm.

\begin{table}[!htbp]
\centering
\caption{\textbf{Sparse geometry at fixed query pixels.} We report accuracy (\%) at three distance thresholds and median point-to-surface distance (cm), averaged over 13 ETH3D scenes.}
\label{tab:geometry}
\scriptsize
\setlength{\tabcolsep}{2.0pt}
\begin{tabular*}{\linewidth}{@{\extracolsep{\fill}}llcccc@{}}
\toprule
Cameras & Method & 1\,cm$\uparrow$ & 2\,cm$\uparrow$ & 5\,cm$\uparrow$ & Median$\downarrow$\\
\midrule
Estimated & VGGT-$\Omega$ & 40.0 & 59.7 & 82.4 & 1.47 \\
 & + \method (default) & 57.5 & 73.4 & 87.4 & 0.80 \\
 & + \method (high res.\@) & \textbf{68.1} & \textbf{80.1} & \textbf{90.3} & \textbf{0.57} \\
\midrule
Ground truth & VGGT-$\Omega$ & 41.7 & 62.2 & 85.8 & 1.49 \\
 & + \method (default) & 63.0 & 76.3 & 88.8 & 0.70 \\
 & + \method (high res.\@) & \textbf{72.4} & \textbf{82.6} & \textbf{91.5} & \textbf{0.49} \\
\bottomrule
\end{tabular*}
\end{table}

\paragraph{Dense visualization.}
To visualize the sparse refinement in a dense point cloud (\cref{fig:teaser}), we robustly fit a scale and shift to each predicted depth map using the refined query depths as references. We back-project the corrected maps with the refined cameras and use the same multi-view fusion procedure before and after refinement.

\subsection{COLMAP and fisheye cameras}
\label{supp:fisheye}
\paragraph{COLMAP initialization.}
COLMAP provides depths only at sparse feature points. To initialize \method, we either interpolate these depths at the query locations or use MoGe-2~\cite{wang2025moge2} to predict monocular depth for each image and align its scale to the sparse COLMAP points. On ETH3D, we use SIFT, exhaustive matching, and COLMAP's default incremental mapper. Images of equal size share a \mbox{SIMPLE\_RADIAL} camera model. We refine the reconstruction on undistorted images using a pinhole model.

\paragraph{Fisheye cameras.}
On TUM-VI~\cite{schubert2018tumvi}, we apply the same feature network directly to raw grayscale images with a $195^\circ$ field of view. We use the dataset's fisheye projection model and restrict alignment to the valid region in both images. On all six sequences, \method with interpolated COLMAP depths achieves lower trajectory error than COLMAP's own bundle adjustment with all intrinsics free (\cref{tab:supp:fisheye}).

\begin{table}[!htbp]
\centering
\caption{\textbf{Fisheye camera trajectories on TUM-VI.} We report absolute trajectory error (cm) on the six room sequences (R1--R6) after similarity alignment to motion capture.}
\label{tab:supp:fisheye}
\scriptsize
\setlength{\tabcolsep}{1.5pt}
\begin{tabular*}{\linewidth}{@{\extracolsep{\fill}}lrrrrrrr@{}}
\toprule
Method & R1 & R2 & R3 & R4 & R5 & R6 & Mean$\downarrow$\\
\midrule
COLMAP & 0.656 & 0.469 & 0.685 & 0.697 & 0.661 & 0.607 & 0.629\\
+ BA (all intrinsics free) & 0.361 & 0.320 & 0.541 & 0.460 & 0.415 & 0.409 & 0.418\\
+ \method & \textbf{0.320} & 0.307 & 0.245 & 0.367 & 0.337 & 0.384 & 0.327\\
+ \method{}, mono.~depth & 0.325 & \textbf{0.303} & \textbf{0.235} & \textbf{0.361} & \textbf{0.332} & \textbf{0.364} & \textbf{0.320}\\
\bottomrule
\end{tabular*}
\end{table}

\subsection{Novel view synthesis}
\label{supp:nvs}
\method also improves novel view synthesis under standard 3DGS training. On the garden scene of Mip-NeRF~360~\cite{barron2022mipnerf360}, refining the \mbox{VGGT-$\Omega$} initialization with \method raises PSNR from 22.61 to 27.72\,dB after 30,000 steps of standard gsplat training~\cite{ye2025gsplat}. With this initialization, gsplat slightly outperforms its COLMAP-initialized counterpart on all three metrics (\cref{tab:supp:nvs}).

We estimate cameras from all 185 images and hold out every eighth image from 3DGS training. We render the 24 held-out views directly from each method's estimated camera poses. Both frameworks train at quarter resolution. We initialize gsplat with the sparse COLMAP points, an equal number of points sampled from the predicted depths, or all points refined by \method. For PERF-GS~\cite{scolari2026perfgs}, we use the balanced preset and time scene loading and training, excluding model loading and compilation.

\begin{table}[!htbp]
\centering
\caption{\textbf{Novel view synthesis on the Mip-NeRF~360 garden scene.} We compare camera and point cloud initializations within each framework. LPIPS uses VGG for PERF-GS and AlexNet for gsplat.}
\label{tab:supp:nvs}
\scriptsize
\setlength{\tabcolsep}{2pt}
\begin{tabular*}{\linewidth}{@{\extracolsep{\fill}}llccc@{}}
\toprule
Framework & Initialization & PSNR$\uparrow$ & SSIM$\uparrow$ & LPIPS$\downarrow$\\
\midrule
PERF-GS (3k) & COLMAP & \textbf{27.27} & \textbf{0.854} & \textbf{0.152} \\
 & VGGT-$\Omega$ & 22.71 & 0.556 & 0.339 \\
 & \quad + \method & 27.07 & \textbf{0.854} & \textbf{0.152} \\
\midrule
gsplat (30k) & COLMAP & 27.65 & 0.871 & 0.070 \\
 & VGGT-$\Omega$ & 22.61 & 0.574 & 0.221 \\
 & \quad + \method & \textbf{27.72} & \textbf{0.872} & \textbf{0.069} \\
\bottomrule
\end{tabular*}
\end{table}

\onecolumn
\section{Complete Benchmark Results}
\label{supp:fulltables}
\method improves pose AUC over its \mbox{VGGT-$\Omega$} initialization on all 25 ETH3D scenes and all 840 Texture-Poor SfM image sets. It also reduces trajectory error on all eight ETH3D-SLAM sequences. On TUM RGB-D, rolling-shutter correction further reduces trajectory error on all nine sequences, both with and without known intrinsics.

\Cref{tab:eth3d,tab:video} expand the comparisons in \cref{tab:main,tab:vid}, respectively. We follow the evaluation protocol of DMap~\cite{dmap2026}. The \mbox{VGGT-$\Omega$} rows report the predictions used to initialize \method. Unless otherwise noted, we take the other baseline results from DMap.
\NewDocumentEnvironment{benchgrid}{m m m +b}{%
  \setlength{\tabcolsep}{0pt}%
  \sbox0{\begin{tabular}[t]{@{}#3}#4\end{tabular}}%
  \setlength{\tabcolsep}{\dimexpr(#1-\wd0)/#2\relax}%
  \begin{tabular}[t]{@{}#3}#4\end{tabular}%
}{}
\begin{table}[!htbp]
\centering
\caption{\textbf{Unordered image reconstruction.} We report mean pose AUC (\%) and computation time (s) per scene on ETH3D and per image set on Texture-Poor SfM.}
\label{tab:eth3d}\label{tab:tp}
\scriptsize
\begin{benchgrid}{0.485\linewidth}{9}{lcccc}
\toprule
ETH3D & @1$^\circ\uparrow$ & @3$^\circ\uparrow$ & @5$^\circ\uparrow$ & Time$\downarrow$ \\
\midrule
MASt3R-SfM~\cite{duisterhof2025mast3rsfm} & 29.22 & 54.09 & 62.47 & 222 \\
VGGT-$\Omega$ + VGGSfM BA~\cite{wang2024vggsfm} & 40.46 & 69.87 & 79.64 & 126 \\
EPO~\cite{durso2026epo} (VGGT-$\Omega$ init) & 48.34 & 76.09 & 84.19 & 10.0 \\
BLASt3R~\cite{leroy2026blast3r} & 54.59 & 74.92 & 80.53 & 21.8 \\
DF-SfM~\cite{he2024dfsfm} & 71.91 & 77.39 & 78.59 & 959 \\
GLUEMAP~\cite{pan2026gluemap} & 76.37 & 88.03 & 91.28 & 329 \\
Dense-SfM~\cite{lee2025densesfm} & 77.03 & 86.59 & 89.08 & 3712 \\
COLMAP + LoMa-G~\cite{schoenberger2016colmap,nordstrom2026loma} & 78.36 & 87.20 & 89.31 & 189 \\
\midrule
\mbox{VGGT-$\Omega$}~\cite{wang2026vggtomega}
& 23.28 & 57.93 & 71.65 & 1.2 \\
DMap (default)~\cite{dmap2026} & \trd{86.97} & \trd{95.26} & \trd{97.13} & \trd{3.9} \\
DMap (high res.\@)~\cite{dmap2026} & \fst{88.64} & \fst{95.93} & \fst{97.54} & 8.8 \\
\method{} (default)
& 83.99 & 94.29 & 96.54 & \fst{1.5} \\
\method{} (high res.\@)
& \snd{87.10} & \snd{95.42} & \snd{97.23} & \snd{1.7} \\
\bottomrule
\end{benchgrid}\hfill
\begin{benchgrid}{0.485\linewidth}{9}{lcccc}
\toprule
Texture-Poor SfM & @3$^\circ\uparrow$ & @5$^\circ\uparrow$ & @10$^\circ\uparrow$ & Time$\downarrow$ \\
\midrule
MASt3R-SfM~\cite{duisterhof2025mast3rsfm} & 7.10 & 18.08 & 42.44 & -- \\
LoFTR~\cite{sun2021loftr} + DF-SfM~\cite{he2024dfsfm} & 26.07 & 35.77 & 45.43 & -- \\
RoMa~\cite{edstedt2024roma} + Dense-SfM~\cite{lee2025densesfm} & 49.94 & 66.23 & 81.41 & -- \\
MV-RoMa~\cite{lee2026mvroma} & 51.79 & 66.77 & 81.74 & -- \\
EPO~\cite{durso2026epo} (VGGT-$\Omega$ init) & 6.11 & 12.87 & 30.38 & \trd{11.2} \\
GLUEMAP~\cite{pan2026gluemap} (VGGT-$\Omega$) & 17.74 & 26.76 & 45.23 & 49.9 \\
VGGT-$\Omega$ + VGGSfM BA~\cite{wang2024vggsfm} & 44.45 & 61.31 & 77.88 & 27.1 \\
BLASt3R~\cite{leroy2026blast3r} & 58.61 & 73.37 & 86.05 & 12.0 \\
COLMAP + LoMa-G~\cite{schoenberger2016colmap,nordstrom2026loma} & \trd{59.42} & \trd{74.02} & \trd{86.42} & 14.4 \\
\midrule
\mbox{VGGT-$\Omega$}~\cite{wang2026vggtomega}
& 3.56 & 11.98 & 37.42 & 0.3 \\
DMap~\cite{dmap2026} & \snd{66.33} & \snd{78.93} & \snd{89.33} & \snd{1.6} \\
\method & \fst{68.12} & \fst{80.09} & \fst{89.90} & \fst{0.5} \\
\bottomrule
\end{benchgrid}
\end{table}

\begin{table}[!htbp]
\centering
\caption{\textbf{Video reconstruction.} Per-sequence ATE (cm) and mean runtime (s) on TUM RGB-D fr1 and ETH3D-SLAM. Colors exclude initialization. Bold marks the best rolling-shutter (RS) results. $\times$ denotes failure.}
\label{tab:video}\label{tab:tum}\label{tab:slam}
\scriptsize
\begin{benchgrid}{\linewidth}{25}{llccccccccccc}
\toprule
& TUM RGB-D fr1, ATE$\downarrow$ & 360 & desk & desk2 & floor & plant & room & rpy & teddy & xyz & Avg.$\downarrow$ & Time$\downarrow$ \\
\midrule
\multirow{10}{*}{\rotatebox{90}{calibrated}}
& ORB-SLAM3~\cite{campos2021orbslam3} & $\times$ & 1.7 & 21.0 & $\times$ & 3.4 & $\times$ & $\times$ & $\times$ & \snd{0.9} & N/A & \\
& DPV-SLAM~\cite{lipson2024dpvslam} & 11.2 & 1.8 & 2.9 & 5.7 & 2.1 & 33.0 & 3.0 & 8.4 & 1.0 & 7.6 & \trd{25} \\
& DROID-SLAM~\cite{teed2021droid} & 11.1 & 1.8 & 4.2 & 2.1 & 1.6 & 4.9 & 2.6 & 4.8 & 1.2 & 3.8 & \snd{23} \\
& BLASt3R~\cite{leroy2026blast3r} & \fst{5.2} & \trd{1.4} & \trd{2.4} & \trd{2.0} & 1.3 & 5.1 & \snd{2.0} & \snd{2.6} & \snd{0.9} & \trd{2.5} & 384 \\
& VidMap~\cite{pataki2026vidmap} & \trd{5.5} & 1.6 & 2.5 & 2.1 & \snd{1.1} & \snd{3.6} & 2.1 & 3.2 & 1.1 & \trd{2.5} & 214 \\
& \mbox{VGGT-$\Omega$}~\cite{wang2026vggtomega} & 8.8 & 2.4 & 3.0 & 6.0 & 2.5 & 12.3 & 1.8 & 3.4 & 1.0 & 4.6 & 13 \\
& DMap & 5.6 & \snd{1.3} & \fst{2.0} & \fst{1.7} & \fst{0.9} & \snd{3.6} & \fst{1.9} & \snd{2.6} & \fst{0.8} & \snd{2.3} & 29 \\
& \method & \snd{5.3} & \fst{1.2} & \snd{2.1} & \fst{1.7} & \snd{1.1} & \fst{3.5} & \snd{2.0} & \fst{2.0} & \snd{0.9}
& \fst{2.2} & \fst{16} \\
\cmidrule{2-13}
& DMap + RS & 1.7 & 1.0 & 1.0 & 1.0 & 0.8 & 1.9 & \textbf{0.6} & 1.6 & 0.5 & 1.1 & 33 \\
& \method{} + RS & \textbf{1.0} & \textbf{0.7} & \textbf{0.8} & \textbf{0.6} & \textbf{0.6} & \textbf{1.7} & \textbf{0.6} & \textbf{1.3} & \textbf{0.4}
& \textbf{0.9} & \textbf{17} \\
\midrule
\multirow{12}{*}{\rotatebox{90}{uncalibrated}}
& CUT3R~\cite{wang2025cut3r} & 17.4 & 59.2 & 54.6 & 66.2 & 46.7 & 91.1 & 5.1 & 84.5 & 12.9 & 48.6 & \fst{7} \\
& MASt3R-SLAM~\cite{murai2025mast3rslam} & 7.0 & 3.2 & 5.5 & 5.6 & 3.5 & 11.8 & 4.1 & 11.6 & 2.0 & 6.0 & 29 \\
& VGGT-SLAM 2.0~\cite{maggio2026vggtslam2} & \snd{5.1} & 4.0 & 5.3 & 11.1 & 4.5 & 7.3 & 2.6 & 4.5 & 10.6 & 6.1 & \snd{9} \\
& LingBot-Map~\cite{chen2026lingbotmap} & 8.7 & 2.8 & 3.9 & 5.5 & 2.9 & 5.4 & 2.4 & 3.4 & 1.5 & 4.1 & 20 \\
& AMB3R~\cite{wang2025amb3r} & \fst{4.5} & 1.8 & 2.8 & 3.7 & 3.4 & \trd{5.2} & 2.6 & 5.2 & \trd{1.1} & 3.4 & 54 \\
& ViPE~\cite{huang2025vipe} & 8.0 & 2.8 & 4.2 & 9.2 & 2.8 & 7.0 & 2.5 & 6.0 & 1.3 & 4.9 & 149 \\
& BLASt3R~\cite{leroy2026blast3r} & 5.7 & 1.8 & 2.9 & \trd{1.8} & 2.2 & 5.8 & 2.5 & \trd{3.2} & \trd{1.1} & \trd{3.0} & 455 \\
& VidMap~\cite{pataki2026vidmap} & 5.5 & \trd{1.7} & \trd{2.6} & 2.5 & \snd{1.1} & 6.8 & \snd{2.1} & 3.3 & \trd{1.1} & \trd{3.0} & 420 \\
& \mbox{VGGT-$\Omega$}~\cite{wang2026vggtomega} & 9.3 & 3.2 & 3.4 & 6.8 & 2.5 & 8.4 & 2.0 & 3.4 & 0.9 & 4.4 & 13 \\
& DMap & \trd{5.2} & \snd{1.3} & \fst{2.0} & \fst{1.4} & \fst{0.9} & \snd{3.8} & \fst{2.0} & \snd{2.4} & \fst{1.0} & \fst{2.2} & 30 \\
& \method & \trd{5.2} & \fst{1.2} & \fst{2.0} & \snd{1.5} & \snd{1.1} & \fst{3.5} & \snd{2.1} & \fst{2.0} & \fst{1.0}
& \fst{2.2} & \trd{16} \\
\cmidrule{2-13}
& DMap + RS & 1.4 & 0.9 & 1.0 & 0.9 & 0.8 & 1.3 & \textbf{0.6} & 1.5 & 0.5 & 1.0 & 34 \\
& \method{} + RS & \textbf{0.7} & \textbf{0.6} & \textbf{0.8} & \textbf{0.5} & \textbf{0.5} & \textbf{0.9} & \textbf{0.6} & \textbf{1.3} & \textbf{0.4}
& \textbf{0.7} & \textbf{18} \\
\bottomrule
\end{benchgrid}

\smallskip
\begin{benchgrid}{\linewidth}{21}{lcccccccccc}
\toprule
ETH3D-SLAM, ATE$\downarrow$ & cables\_1 & cam.\_shake\_1 & einstein\_1 & plant\_1 & plant\_2 & sofa\_1 & table\_3 & table\_7 & Avg.$\downarrow$ & Time$\downarrow$ \\
\midrule
VGGT-SLAM 2.0~\cite{maggio2026vggtslam2} & 41.3 & 2.7 & 4.5 & 3.8 & 1.9 & 7.6 & 4.7 & 6.2 & 9.1 & \fst{4} \\
LingBot-Map~\cite{chen2026lingbotmap} & 19.6 & 3.0 & 4.1 & 2.0 & 1.3 & 5.7 & 4.5 & 4.2 & 5.6 & \snd{12} \\
AMB3R~\cite{wang2025amb3r} & 2.8 & 2.6 & 1.8 & 0.8 & 0.9 & 3.0 & 5.9 & 2.8 & 2.6 & 33 \\
ViPE~\cite{huang2025vipe} & \trd{1.3} & 2.1 & 1.1 & \trd{0.3} & 0.4 & 1.5 & 1.2 & 4.4 & 1.5 & 104 \\
BLASt3R~\cite{leroy2026blast3r} & 1.5 & 1.5 & 0.9 & 0.4 & 0.3 & 1.7 & 1.9 & 1.8 & 1.2 & 401 \\
VidMap~\cite{pataki2026vidmap} & \trd{1.3} & \trd{1.4} & \trd{0.4} & \trd{0.3} & \fst{0.2} & \fst{0.3} & \trd{0.5} & \trd{0.6} & \trd{0.6} & 298 \\
\mbox{VGGT-$\Omega$}~\cite{wang2026vggtomega} & 6.2 & 1.7 & 1.5 & 0.5 & 0.4 & 2.2 & 1.8 & 2.0 & 2.0 & 10 \\
DMap~\cite{dmap2026} & \snd{0.9} & \snd{1.1} & \fst{0.3} & \fst{0.2} & \fst{0.2} & \snd{0.5} & \snd{0.4} & \snd{0.4} & \snd{0.5} & 23 \\
\method & \fst{0.3} & \fst{1.0} & \fst{0.3} & \fst{0.2} & \fst{0.2} & \snd{0.5} & \fst{0.3} & \fst{0.3}
& \fst{0.4} & \snd{12} \\
\bottomrule
\end{benchgrid}
\end{table}

\end{document}